\pdfoutput=1

\documentclass[10pt,twocolumn,letterpaper]{article}

\usepackage[pagenumbers]{cvpr}      %

\usepackage{graphicx}
\usepackage{amsmath}
\usepackage{amssymb}
\usepackage{booktabs}

\usepackage[table]{xcolor}
\usepackage{multirow}
\usepackage{makecell}
\usepackage{siunitx}
\usepackage{enumitem}
\usepackage{xspace}

\DeclareSIUnit{\fps}{fps}
\DeclareSIUnit{\poll}{poll}
\DeclareSIUnit{\call}{call}

\newcommand{\VETsdef}{visual evidence targets (VETs)\xspace}
\newcommand{\VET}{VET\xspace}
\newcommand{\VETs}{VETs\xspace}

\definecolor{cvprblue}{rgb}{0.21,0.49,0.74}
\usepackage[pagebackref,breaklinks,colorlinks,allcolors=cvprblue]{hyperref}
\usepackage{enumitem}
\usepackage{multirow}
\usepackage[table]{xcolor}
\usepackage{colortbl}
\usepackage{arydshln}

\newcolumntype{O}{>{\columncolor{orange!20}}l}  
\newcolumntype{G}{>{\columncolor{green!20}}l}
\newcolumntype{R}{>{\columncolor{red!20}}l}
\newcolumntype{A}{>{\columncolor{gray!20}}l}
\newcolumntype{B}{>{\columncolor{blue!20}}l}
\def\confName{CVPR}
\def\confYear{2027}

\title{Decoupling Seeking from Reasoning for Streaming Video Understanding}

\author{Yupei Guo$^{1}$ \quad Zongshang Pang$^{1}$ \quad Mayu Otani$^{2}$ \quad Junhao Chen$^{1}$ \quad Zhiqian Yang$^{1}$ \quad Yuta Nakashima$^{1}$\\
$^{1}$The University of Osaka \qquad $^{2}$CyberAgent, Inc.\\
{\tt\small \{yupei, pangzs\}@im.sanken.osaka-u.ac.jp}
}

\begin{document}
\twocolumn[{%
\renewcommand\twocolumn[1][]{#1}%
\maketitle
\begin{center}
  \includegraphics[height=0.2065\textwidth]{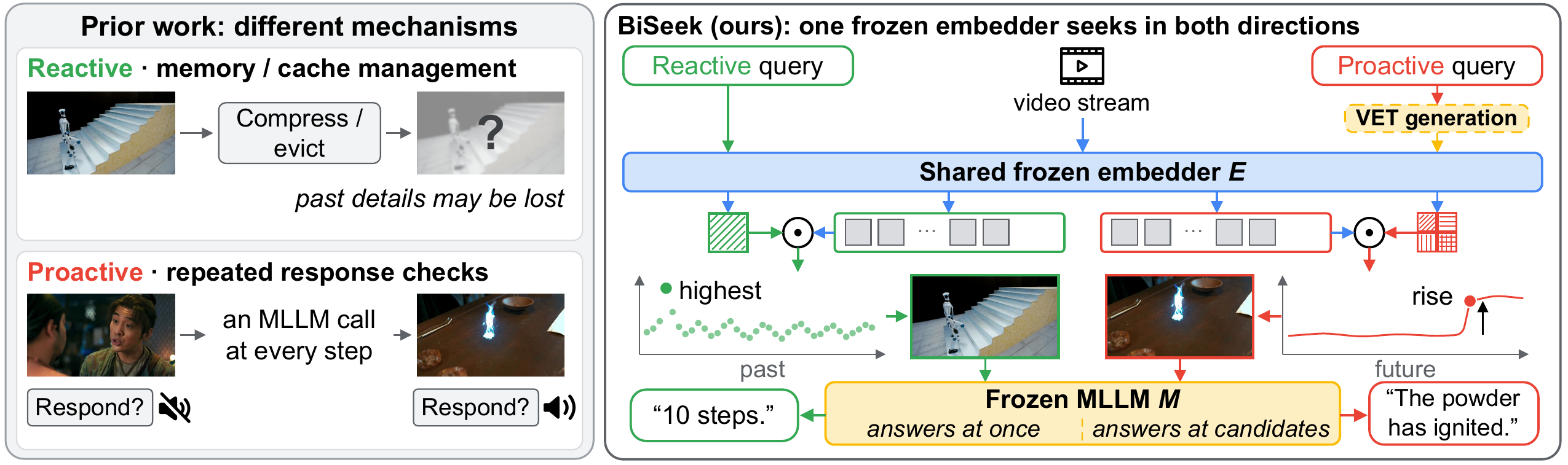}%
  \hspace{0.004\textwidth}%
  \includegraphics[height=0.2065\textwidth]{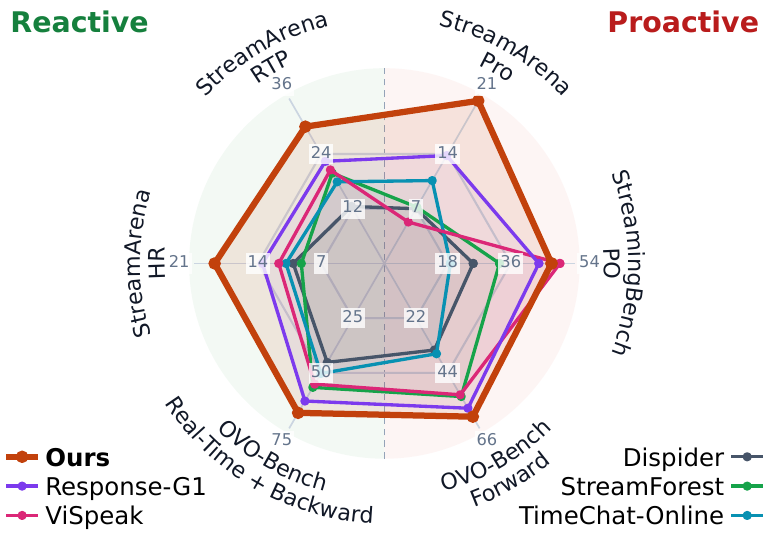}
  \captionof{figure}{%
    \textbf{One frozen embedder to seek evidence for both reactive and proactive streaming.}
    \emph{(Left)} Prior methods rely on different mechanisms for accessing past evidence (reactive) and for timing responses (proactive), whereas BiSeek (ours) serves both with one frozen embedder.
    For a reactive query, BiSeek retrieves the past frames with the highest cosine similarity ($\odot$ in the figure) to it, and for a proactive query, it flags a candidate frame when the similarity to the query and its anticipated evidence, coined \emph{visual evidence targets}, rises. A frozen multimodal LLM (MLLM) answers from the retrieved frames or verifies the candidate frame.
    \emph{(Right)} On three streaming benchmarks, BiSeek is best on five of the six reactive and proactive accuracy metrics on multiple benchmarks..}
  \label{fig:intro}
\end{center}
}]
\begin{abstract}
A streaming video assistant must answer questions about the past (reactive queries) and respond when a certain event occurs (proactive queries), under a limited inference budget.
Both types of queries share the same intermediate goal of spotting relevant evidence in the video stream.
Nevertheless, prior work mostly handles them with separate pipelines, because the evidence for a reactive query already exists when the query arrives, whereas the evidence for a proactive query has yet to appear.
Reactive methods therefore keep a memory of the past, and proactive methods train or prompt a model to decide when to respond.
We present BiSeek, a lightweight and training-free framework that decouples evidence seeking from reasoning: one frozen multimodal embedder seeks the evidence for both kinds of query, and a frozen multimodal large language model (MLLM) reasons over it.
For a reactive query, the embedder retrieves the past frames that best match the query, and the MLLM answers in one call from these frames and the recent frames.
For a proactive query, the MLLM first generates \VETsdef, short descriptions of what the evidence would look like. 
We then use the same frozen embedder to compute the relevance of the incoming frames to the query and its \VETs{} to select candidate moments, and the MLLM answers the query only at these moments instead of at every step.
BiSeek achieves the best overall results on three streaming video understanding benchmarks.
On the hour-long StreamArena, it raises the accuracy for reactive queries from 15.1 to 18.8 and proactive accuracy from 13.4 to 20.3 over the strongest baselines.
It also keeps only 2.27\,MiB of embeddings for the past on average and keeps up with a live stream.
\end{abstract}

\section{Introduction}
\label{sec:intro}

Streaming video understanding requires identifying visual evidence relevant to a user's query as the video unfolds~\cite{Li2025ovobench,Lin2024streamingbench,Zhang2026streamarena}.
Depending on the query, this evidence may lie in either temporal direction.
For a reactive query, such as asking which of two people seen an hour ago was carrying a bag, the evidence lies in the observed history~\cite{Kim2025infinipotv,Zhang2026hermes,Ning2025livevlm}.
For a proactive query, such as asking to be notified when a pool player wins the game, it has yet to appear and must be detected in the incoming video~\cite{Chen2024videollmonline,Wang2025mmduet,Wang2026mmduet2}.

Existing approaches build on multimodal large language models (MLLMs), which generate the final answer, and handle the two kinds of query in different ways.
For reactive queries, ReKV~\cite{Di2025rekv} and StreamKV~\cite{Chen2026streamkv} keep the key-value caches of the MLLM over the stream and retrieve the parts relevant to a query when it arrives.
This retrieval is triggered by the query and looks only backward, so it cannot detect when the event of a proactive query occurs.
For proactive queries, ViSpeak~\cite{Fu2025vispeak} attaches to the MLLM a binary classification head that decides when to respond, trained jointly with the MLLM as part of several task-specific fine-tuning stages.
Response-G1~\cite{Ma2026responseg1} handles both kinds of query without fine-tuning, but it prompts the MLLM at every frame to decide whether to respond, which makes monitoring a long stream computationally expensive.

Although the two kinds of query look in opposite directions, both begin with the same step: judging which video content is relevant to the query, whether in the observed history or in the incoming frames.
Seen this way, deciding when to respond to a proactive query is not a separate timing problem but largely the forward counterpart of retrieval: the moment to respond is when relevant evidence appears.
Both kinds of query thus reduce to one relevance judgment, and since this judgment does not involve generating an answer, it is unclear whether a costly MLLM is needed at all.
Multimodal embedders such as GME~\cite{Zhang2025gme}, VLM2Vec~\cite{Jiang2025vlm2vec} and Qwen3-VL-Embedding~\cite{li2026qwen3} are trained for exactly this kind of judgment and are efficient enough to run continuously over a stream.
This motivates decoupling the search over the stream from the MLLM and unifying its backward and forward directions with a single lightweight embedder.

We present \emph{BiSeek}, a training-free framework that assigns continuous perception to a frozen embedder and reasoning to a frozen MLLM (\cref{fig:intro}).
For reactive queries, the observed stream is kept as a compact index of segment embeddings that, unlike a key-value cache, remains lightweight yet fully searchable over hours of video.
Proactive queries pose a different difficulty: a query such as ``when the player wins the game'' rarely depicts what the event looks like on screen.
The MLLM therefore translates it once into \emph{visual evidence targets} (VETs), \eg, the black ball dropping into a pocket, and the embedder watches the incoming stream for them.
The MLLM is thus consulted only when a query arrives and at the candidate moments the embedder surfaces, substantially reducing the number of MLLM calls without sacrificing response timing.

We evaluate BiSeek on three streaming benchmarks that span both directions (\cref{fig:intro}, right).
On the hour-long videos of StreamArena, it raises accuracy on the distant past from 15.1 to 18.8 and proactive accuracy from 13.4 to 20.3 over the strongest baselines.
It also leads all three categories of OVO-Bench and, on StreamingBench, is surpassed only on proactive output, by the fine-tuned ViSpeak.
Even with the older Qwen2-VL-7B, BiSeek outperforms every trained streaming model on OVO-Bench.

\section{Related Work}
\label{sec:related}

\noindent\textbf{Streaming Memory and Retrieval}
Reactive queries need evidence from an observed history that grows with the stream.
Cache-based methods compress, evict, or quantise key-value states to limit their growth as the stream lengthens~\cite{Xiao2024streamingllm,Zhang2023h2o,Li2024snapkv,Kim2025infinipotv,Yao2025timechatonline,Zhang2026hermes}, while summarization methods condense past frames into a fixed-capacity memory and answer later queries from it~\cite{Zhang2025flashvstream,Wang2025videollamb,Zeng2025streamforest,Xie2026fluxmem,Ge2026selectstream}.
Retrieval-based methods keep a larger store of historical content, such as cached states, captions or frame features, and select the relevant part when a query arrives~\cite{Di2025rekv,Ning2025livevlm,Chen2026streamkv,Luo2025videorag,Wang2024videoagent}.
These strategies are often combined, and each is limited by what it stores: a full key-value cache grows with every frame, and compressed states and summaries cannot recover discarded details.
BiSeek instead keeps one embedding per segment from a frozen embedder, a compact index that is independent of the MLLM and also serves the forward direction.

\noindent\textbf{Proactive Response Timing}
Proactive tasks require deciding when to respond.
Some methods express this through silence-or-response tokens~\cite{Chen2024videollmonline,Wang2025mmduet,Wang2026mmduet2}, while others use trained decision heads~\cite{Qian2025dispider,Fu2025vispeak,Azad2026streamready,Kim2026stride,Yan2026proactvl} or a small activation model preceding a frozen MLLM~\cite{Wang2025streambridge}.
Another line uses the MLLM's outputs to determine response timing~\cite{Yang2025livestar,Ding2025streammind,Yang2026livestarpro,Yao2026streamingharness,Ma2026responseg1}.
TimeChat-Online instead derives response times from query-agnostic scene transitions~\cite{Yao2025timechatonline}, while concurrent work trains a query parser that produces visual proposals for response timing~\cite{Zheng2026emgarde}.
What most of them share is a reliance on a trained component or repeated MLLM inference for timing, with long-horizon evidence left to additional clip retrieval or memory structures~\cite{Qian2025dispider,Wang2025streambridge,Yang2026livestarpro}.
BiSeek instead times responses by matching \VETs{} to incoming segments with the frozen embedder, which needs neither training nor per-step MLLM inference and also retrieves long-horizon evidence.

\noindent\textbf{Training-Free Pipelines and Embedders}
Contrastive image-text models (\eg, CLIP~\cite{Radford2021clip}) and embedders built on multimodal LLMs~\cite{Jiang2025vlm2vec,Zhang2025gme,li2026qwen3,Team2025opsmmembedding} provide pretrained representations for matching text to visual content and are commonly used to retrieve or rank items for a given query.
Training-free video pipelines reuse existing models in different ways: SimpleStream answers from the most recent frames~\cite{Shen2026simplestream}, SlowFast-LLaVA organizes video input into streams with different frame rates and spatial resolutions~\cite{Xu2025slowfastllava}, and FreeRet uses a multimodal LLM for embedding retrieval followed by reranking~\cite{Zhu2026freeret}.
Several streaming memory methods are likewise applied to frozen models without further training~\cite{Kim2025infinipotv,Di2025rekv,Zhang2026hermes,Ning2025livevlm}.
Yet these methods answer a question only once it is supplied, and do not monitor the stream for a future response opportunity.

\begin{figure*}[t]
  \centering
  \includegraphics[width=\textwidth]{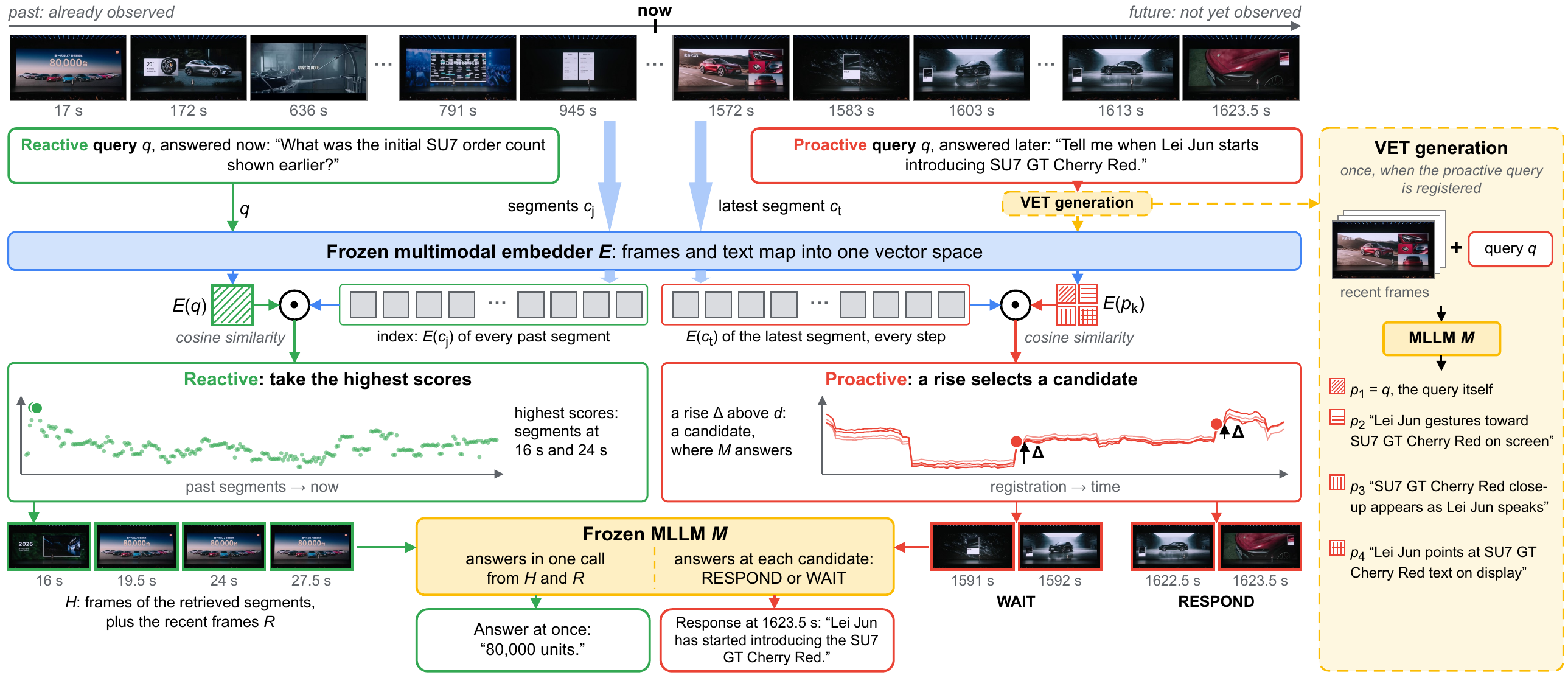}
  \caption{%
    \textbf{Overview of BiSeek.}
    Both directions run through one pipeline: the frozen embedder $E$ turns video segments and text into vectors, $\odot$ is their cosine similarity, and the frozen MLLM $M$ answers.
    \emph{Left:} a reactive query is scored against every stored segment of the past, and $M$ answers from the frames of the segments with the highest scores and the recent frames.
    \emph{Right:} $M$ generates \VETs{} once from a proactive query and the recent frames (far right), each \VET{} is scored against the latest segment, a rise in the score marks a candidate, and $M$ answers there or waits.
    All frames come from one StreamArena video, and the two requests, asked at different times, are shown at one moment; the curves are the embedder's scores on this video, the proactive ones replayed offline.}
  \label{fig:method}
\end{figure*}

\section{Method}
\label{sec:method}

BiSeek decouples the search for evidence from the reasoning over it (\cref{fig:method}).
A frozen multimodal embedder encodes the stream as it arrives and each query when it is posed, and the similarity between the two locates the evidence in either direction: for a reactive query, the most similar segments of the past are retrieved, and for a proactive query, a rise in similarity to the incoming segments marks a candidate moment.
A frozen MLLM then answers from the frames so selected, and no parameter is trained.
We describe in turn how the stream (\cref{sec:stream}) and the query (\cref{sec:query}) are encoded, how evidence is sought in the two directions (\cref{sec:seek}), and how the MLLM answers (\cref{sec:answer}).

\noindent\textbf{Problem setup:}
A video stream arrives as frames $x_1, x_2, \ldots$ sampled at a fixed rate, and at time $t$ only $x_{1:t}$ has been observed.
A query $q$ arrives at time $t_q$.
A \emph{reactive} query is answered immediately from $x_{1:t_q}$, although its evidence may lie far in the past.
A \emph{proactive} query is instead \emph{registered} at $t_q$, \ie, kept active while the stream is monitored for it, and is answered at a later time, when its evidence appears, so the system must also decide whether the incoming frames suffice as evidence.
We write $E$ for the embedder, which maps a text or a video segment to a unit vector in a shared space $\mathbb{R}^D$, and $M$ for the MLLM.

\subsection{Stream Encoding}
\label{sec:stream}

$E$ encodes the stream in two views: the observed history, kept as an index for reactive queries, and the incoming stream, followed through its latest segment for proactive ones.
Both views are built from short segments rather than single frames, and $E$ encodes the frames of a segment jointly as one input; averaging per-frame embeddings instead lowers proactive accuracy markedly (\cref*{sec:supp_embedder} of the supplementary material).

\noindent\textbf{Observed history:}
Every $L_{\mathrm{r}}$ consecutive frames form a segment $c_j$, and its vector $E(c_j)$ is stored in a retrieval index $\mathcal{V}$ together with its time span.
These segments do not overlap, so each frame is encoded once and the index grows by one vector per segment.
The index holds only vectors and time spans, while the frames stay in the stored video and are fetched when a query selects them, which keeps the index small and independent of $M$.

\noindent\textbf{Incoming stream:}
The latest segment $\tilde{c}_t$ consists of the last $L_{\mathrm{p}}$ frames at time $t$, and $E$ encodes it at every step while a proactive query is pending.
Consecutive latest segments share frames, so the vision encoder of $E$ processes each frame once, and only the joint encoding of the segment is repeated at every step.

\subsection{Query Encoding}
\label{sec:query}

The same $E$ embeds the query, represented as a set of text targets $\mathcal{P} = \{p_k\}_{k=1}^{K}$ whose vectors $E(p_k)$ are computed once, when the query arrives.
A reactive query is its own single target, whereas a proactive query is expanded with generated targets.

\noindent\textbf{Reactive queries:}
For a reactive query, $\mathcal{P} = \{q\}$ suffices: such a query often names what its evidence shows, and retrieval only has to rank the stored segments against one another; generated targets do not improve it (\cref{sec:ablation}).

\noindent\textbf{Proactive queries:}
A proactive query typically concerns evidence that it does not describe, and each incoming segment must be judged on its own rather than ranked against others.
$E$ is not trained to infer such evidence from $q$, so matching $q$ directly against the stream can miss it.
BiSeek therefore complements $q$ with \VETsdef{}: short textual descriptions of the visual evidence anticipated for $q$, which let $E$ find it through plain text-video similarity (\cref{fig:method}, far right).
The target set becomes $\mathcal{P} = \{q, p_2, \ldots, p_K\}$, in which the query is kept as the first target, $p_1 = q$, and the remaining $K-1$ targets are \VETs{} written by $M$.

\noindent\textbf{\VET{} generation:}
Because the evidence has yet to appear, $M$ cannot describe it from observation; we instead prompt $M$ once, when $q$ is registered, to anticipate the future views, transitions or visible results of the event.
The prompt asks for several complementary \VETs{} rather than one: an event can become visible in different ways, and the rise of any single target is enough to raise a candidate.
It also asks that each \VET{} preserve the details that distinguish the event, such as its people, objects and order.
$M$ also receives the latest frames, but only to identify the people and objects that the query refers to, not as evidence (full prompt in \cref*{sec:supp_impl} of the supplementary material).
The \VETs{} thus describe evidence that might be observed, without asserting that it is present.
\Cref{sec:ablation} shows that both the complementary \VETs{} and the retained query contribute.

\subsection{Evidence Seeking}
\label{sec:seek}

Both directions compare a target $p$ with a segment $c$ by the same score,
\begin{equation}
  s(p, c) = E(p)^{\top} E(c),
  \label{eq:score}
\end{equation}
the cosine similarity of their vectors ($\odot$ in \cref{fig:method}).
They differ in which segments are scored and in how the scores are read.

\noindent\textbf{Backward retrieval:}
When a reactive query arrives at $t_q$, every segment in $\mathcal{V}$ is scored against $q$, which costs one matrix-vector product because the segment vectors are already stored.
BiSeek greedily selects the highest-scoring segments, skipping any segment adjacent to one already selected, so that the selection covers distinct moments rather than the neighbors of a single one.
Frames drawn evenly from the selected segments form the historical evidence $H$.

\noindent\textbf{Forward detection:}
Once a proactive query is registered at $t_q$, the query and its \VETs{}, \ie, the targets $p_1, \ldots, p_K$, are each scored against the latest segment at every time $t$, so that $s_k(t) = s(p_k, \tilde{c}_t)$ traces one score curve per target.
Whereas a reactive query ranks its scores over the past, a proactive query must read each curve against its own history: similarity levels differ between targets and between videos, so no common level separates the requested event from the rest of the stream.
Changes in a monitored signal have served as response cues in earlier work~\cite{Yao2025timechatonline,Zheng2026emgarde}.
BiSeek measures how far each score has risen over a lookback of $\tau$ seconds,
\begin{equation}
  \Delta_k(t) = s_k(t) - s_k(t-\tau),
  \label{eq:rise}
\end{equation}
and lets $k^{\ast}$ denote the target with the largest rise at time $t$.
Time $t$ becomes a candidate when
\begin{equation}
  \Delta_{k^{\ast}}(t) > d \quad \text{and} \quad s_{k^{\ast}}(t) > \bar{s}_{k^{\ast}}(t),
  \label{eq:candidate}
\end{equation}
where $d$ is a fixed rise threshold and $\bar{s}_{k}(t)$ is the mean of $s_k$ since registration.
The first condition asks for a sharp rise, and the second rejects a rise that only recovers from a dip.
A candidate is also dropped when its segment nearly duplicates that of a recent candidate, as measured by the similarity of their vectors.

\subsection{Answering}
\label{sec:answer}

In both directions, $M$ answers $q$ from the frames that seeking brings to it.

\noindent\textbf{Reactive queries:}
A reactive query is answered once, at $t_q$, from the historical evidence and the most recent frames $R$, $\hat{y} = M(q, H \cup R)$, so it costs exactly one MLLM call.

\noindent\textbf{Proactive queries:}
A candidate is a cue to look, not yet a decision to respond: the rise in similarity may be a false alarm, or the event may still be unfolding.
At each candidate, $M$ therefore inspects the latest few frames and either answers $q$ (\textsc{respond}) or defers (\textsc{wait}).
It is asked repeatedly over a short answering window, and BiSeek responds the first time $M$ answers; otherwise monitoring resumes.
$E$ thus runs at every step but only nominates the moments at which $M$ looks, and $M$ makes the decision to respond.
A proactive query thus costs one call to generate the \VETs{} plus the calls of its answering windows, while every other step is handled by $E$ alone.
Whether the query then ends or stays registered follows from the task (\cref*{sec:supp_impl} of the supplementary material).

\begin{table*}[t]
  \caption{%
    Comparison on StreamArena, all methods judged by the same local judge.
    Pro is accuracy on both timing and content; \cref{tab:cost} and \cref{fig:efficiency} report timing accuracy.
    HR layers group queries by how far back the evidence lies ($\le$5, 5--15, 15--30 and $>$30\,min), Pro layers by how long after the query the event occurs ($\le$30\,s, 30\,s--4\,min and $>$4\,min).
    $^\ddagger$Waits at most 180\,s instead of 600\,s.}
  \centering
  \footnotesize
  \setlength{\tabcolsep}{8.5pt}
  \resizebox{\textwidth}{!}{%
  \begin{tabular}{@{}ll>{\columncolor{gray!12}}c>{\columncolor{gray!12}}c*{4}{c}>{\columncolor{gray!12}}c*{3}{c}@{}}
    \toprule
    \multirow{2}{*}{Method} & \multirow{2}{*}{Backbone} & \multicolumn{1}{c}{RTP} & \multicolumn{5}{c}{HR} & \multicolumn{4}{c}{Pro} \\
    \cmidrule(lr){3-3} \cmidrule(lr){4-8} \cmidrule(lr){9-12}
    & & All & All & L1 & L2 & L3 & L4 & All & L1 & L2 & L3 \\
\midrule
\multicolumn{12}{A}{\textit{Trained streaming video LLMs}} \\
Flash-VStream~\cite{Zhang2025flashvstream} & Qwen2-VL-7B & 11.8 & 10.7 & 14.9 & 9.1 & 11.4 & 8.8 & -- & -- & -- & -- \\
ViSpeak-s3~\cite{Fu2025vispeak} & VITA-1.5-7B & 20.5 & 11.7 & 13.8 & 12.7 & 12.0 & 7.7 & 4.5 & 11.2 & 1.4 & 0.0 \\
StreamForest~\cite{Zeng2025streamforest} & Qwen2-VL-7B & 19.8 & 9.2 & 9.4 & 8.2 & 10.9 & 9.3 & 5.9 & 12.7 & 2.8 & 1.1 \\
TimeChat-Online~\cite{Yao2025timechatonline} & Qwen2.5-VL-7B & 17.9 & 10.9 & 13.8 & 11.2 & 10.3 & 8.2 & 10.5 & 14.3 & 8.8 & \textbf{7.5} \\
Em-Garde~\cite{Zheng2026emgarde} & Qwen2.5-VL-7B & 14.4 & 12.5 & \underline{18.2} & 11.5 & 11.4 & 9.9 & 5.0 & 10.4 & 2.6 & 1.1 \\
MMDuet2$^\ddagger$~\cite{Wang2026mmduet2} & Qwen2.5-VL-3B & -- & -- & -- & -- & -- & -- & 6.5 & 12.0 & 4.5 & 0.0 \\
\midrule
\multicolumn{12}{O}{\textit{Training-free streaming methods}} \\
InfiniPot-V~\cite{Kim2025infinipotv} & Qwen3-VL-8B & 21.3 & 15.1 & \textbf{19.9} & 16.7 & 12.0 & 10.4 & -- & -- & -- & -- \\
HERMES~\cite{Zhang2026hermes} & Qwen3-VL-8B & 19.0 & 12.3 & 17.1 & 13.3 & 11.4 & 6.6 & -- & -- & -- & -- \\
SimpleStream~\cite{Shen2026simplestream} & Qwen3-VL-8B & 22.8 & 5.5 & 9.9 & 5.5 & 4.3 & 2.2 & -- & -- & -- & -- \\
Response-G1~\cite{Ma2026responseg1} & Qwen3-VL-8B & 22.4 & 13.5 & 14.9 & \underline{17.6} & 12.0 & 6.0 & 13.4 & 20.1 & 11.1 & \underline{5.4} \\
BiSeek (ours) & Qwen2.5-VL-7B & \underline{25.5} & \underline{16.0} & \underline{18.2} & 17.3 & \underline{15.2} & \underline{12.1} & \underline{15.9} & \underline{23.9} & \underline{13.3} & \underline{5.4} \\
BiSeek (ours) & Qwen3-VL-8B & \textbf{30.0} & \textbf{18.8} & 16.6 & \textbf{21.5} & \textbf{20.1} & \textbf{13.7} & \textbf{20.3} & \textbf{29.3} & \textbf{17.5} & \textbf{7.5} \\
    \bottomrule
  \end{tabular}}
  \label{tab:sa}
\end{table*}

\section{Experiments}
\label{sec:exp}

\subsection{Setup}
\label{sec:setup}

\noindent\textbf{Benchmarks and Metrics:}
We evaluate on three streaming benchmarks, each with reactive and proactive tasks.
StreamArena~\cite{Zhang2026streamarena} is a benchmark of hour-long videos with open-ended questions about the current scene (RTP) and the distant past (HR), and proactive queries that ask for a response when an event happens (Pro).
StreamingBench~\cite{Lin2024streamingbench} asks multiple-choice questions about the current scene and the earlier context, and its proactive output task (PO) requires a response within 2\,s of the annotated time.
OVO-Bench~\cite{Li2025ovobench} covers real-time perception, backward tracing and forward active responding.
We report accuracy (\%) on every task.
For efficiency, we report the memory kept for the past and the model time per query or per second of video.

\noindent\textbf{Implementation:}
$E$ is Qwen3-VL-Embedding-2B and $M$ is Qwen3-VL-8B-Instruct~\cite{Bai2025qwen3vl}, both frozen.
Video frames are sampled at 1\,fps.
Each proactive query has $K=4$ targets, the query itself and three \VETs{}, and a candidate requires a rise of $d=0.03$ over $\tau=1$\,s.
For reactive queries, the index stores one vector per segment of four frames, and $M$ answers from four retrieved and four recent frames.
Experiments run on eight NVIDIA A100 and eight A6000 GPUs.
Further implementation details and results are provided in \cref*{sec:supp_impl} of the supplementary material.

\subsection{Main Results}
\label{sec:main_results}

\begin{table*}[t]
  \caption{%
    Comparison on StreamingBench.
    PO (Proactive Output) is the proactive task; all others are reactive.}
  \centering
  \footnotesize
  \setlength{\tabcolsep}{3pt}
  \resizebox{\textwidth}{!}{%
  \begin{tabular}{@{}ll*{10}{c}>{\columncolor{gray!12}}c*{4}{c}>{\columncolor{gray!12}[\tabcolsep][0pt]}c@{}}
    \toprule
    \multirow{2}{*}{Method} & \multirow{2}{*}{Backbone} & \multicolumn{11}{c}{Real-Time Visual Understanding (RT)} & \multicolumn{5}{c}{Contextual Understanding (CU)} \\
    \cmidrule(lr){3-13} \cmidrule(lr){14-18}
    & & OP & CR & CS & ATP & EU & TR & PR & SU & ACP & CT & All & ACU & MCU & SQA & PO & All \\
\midrule
\multicolumn{18}{A}{\textit{Trained streaming video LLMs}} \\
Dispider~\cite{Qian2025dispider} & Qwen2-VL-7B & 74.9 & 75.5 & 74.1 & 73.1 & 74.4 & 59.9 & 76.1 & 62.9 & 62.2 & 45.8 & 67.6 & 39.6 & 27.7 & 34.8 & 25.3 & 31.9 \\
ViSpeak-s3~\cite{Fu2025vispeak} & VITA-1.5-7B & 79.8 & 71.1 & 81.4 & 78.8 & 74.5 & 70.1 & 63.9 & 64.2 & 71.4 & 28.0 & 70.4 & 49.2 & 36.4 & 39.2 & \textbf{50.0} & 43.7 \\
StreamForest~\cite{Zeng2025streamforest} & Qwen2-VL-7B & 83.1 & \textbf{82.8} & 82.7 & 84.3 & 77.5 & 78.2 & 76.9 & 69.1 & 75.6 & \underline{54.4} & 77.3 & 36.0 & 36.8 & 45.2 & 32.8 & 37.7 \\
TimeChat-Online~\cite{Yao2025timechatonline} & Qwen2.5-VL-7B & 80.8 & 79.7 & 80.8 & 83.3 & 74.8 & 78.8 & 78.7 & 64.2 & 68.8 & \textbf{58.0} & 75.3 & 41.2 & 30.4 & 42.8 & 18.8 & 33.3 \\
Em-Garde~\cite{Zheng2026emgarde} & Qwen2.5-VL-7B & 80.4 & 74.2 & 89.9 & 84.0 & \underline{78.9} & 82.2 & \textbf{87.0} & 71.1 & 68.8 & 42.5 & 75.8 & -- & -- & -- & 37.2 & -- \\
\midrule
\multicolumn{18}{O}{\textit{Training-free streaming methods}} \\
StreamKV~\cite{Chen2026streamkv} & Qwen3-VL-8B & 80.9 & \underline{82.0} & 86.1 & 85.2 & 77.4 & 84.7 & \underline{84.3} & 67.1 & 74.5 & 51.8 & 78.0 & -- & -- & -- & -- & -- \\
HERMES~\cite{Zhang2026hermes} & Qwen3-VL-8B & 84.5 & 79.7 & 89.9 & 88.8 & 76.7 & 88.2 & \textbf{87.0} & \textbf{76.8} & \underline{79.0} & 49.2 & \underline{81.3} & -- & -- & -- & -- & -- \\
SimpleStream~\cite{Shen2026simplestream} & Qwen3-VL-8B & 84.5 & 73.4 & \underline{92.7} & 89.2 & 76.3 & 90.0 & 82.4 & 74.4 & 78.8 & 41.5 & 80.5 & -- & -- & -- & -- & -- \\
Response-G1~\cite{Ma2026responseg1} & Qwen3-VL-8B & 84.0 & 78.1 & 88.0 & 84.6 & 74.8 & 83.5 & 83.3 & 63.0 & 69.3 & \textbf{58.0} & 77.5 & 41.2 & 40.8 & 48.0 & 44.0 & 43.5 \\
BiSeek (ours) & Qwen2-VL-7B & \underline{88.6} & 75.8 & 88.6 & \underline{89.7} & 76.0 & \underline{91.6} & 71.3 & 73.6 & 78.1 & 39.4 & 80.3 & \underline{54.0} & \underline{46.0} & \underline{54.4} & 44.0 & \underline{49.6} \\
BiSeek (ours) & Qwen3-VL-8B & \textbf{89.2} & 76.6 & \textbf{94.3} & \textbf{92.3} & \textbf{79.8} & \textbf{96.0} & 83.3 & \underline{75.6} & \textbf{81.5} & 42.0 & \textbf{83.6} & \textbf{62.0} & \textbf{52.8} & \textbf{54.8} & \underline{47.6} & \textbf{54.3} \\
    \bottomrule
  \end{tabular}}
  \label{tab:sb}
\end{table*}

\begin{table*}[t]
  \caption{%
    Comparison on OVO-Bench.
    Forward Active Responding is proactive; the other two categories are reactive.
    Overall is the mean of the three category averages.}
  \centering
  \footnotesize
  \setlength{\tabcolsep}{3pt}
  \resizebox{\textwidth}{!}{%
  \begin{tabular}{@{}ll*{6}{c}>{\columncolor{gray!12}}c*{3}{w{c}{21.6pt}}>{\columncolor{gray!12}}w{c}{21.6pt}*{3}{w{c}{23.7pt}}>{\columncolor{gray!12}}w{c}{23.7pt}>{\columncolor{gray!12}[\tabcolsep][0pt]}c@{}}
    \toprule
    \multirow{2}{*}{Method} & \multirow{2}{*}{Backbone} & \multicolumn{7}{c}{Real-Time Visual Perception (RT)} & \multicolumn{4}{c}{Backward Active Tracing (BT)} & \multicolumn{4}{c}{Forward Active Responding (FAR)} & \multicolumn{1}{c@{}}{} \\
    \cmidrule(lr){3-9} \cmidrule(lr){10-13} \cmidrule(lr){14-17}
    & & OCR & ACR & ATR & STU & FPD & OJR & Avg & EPM & ASI & HLD & Avg & REC & SSR & CRR & Avg & Overall \\
\midrule
\multicolumn{18}{A}{\textit{Trained streaming video LLMs}} \\
Dispider~\cite{Qian2025dispider} & Qwen2-VL-7B & 57.1 & 49.5 & 62.1 & 44.4 & 61.4 & 51.6 & 54.3 & 48.5 & 55.4 & 4.3 & 36.1 & 18.2 & 37.5 & 48.8 & 34.8 & 41.7 \\
ViSpeak-s3~\cite{Fu2025vispeak} & VITA-1.5-7B & 75.2 & 66.1 & 73.3 & 52.3 & 69.3 & 69.0 & 67.5 & 57.6 & 62.2 & 8.6 & 42.8 & 33.0 & 65.0 & 60.4 & 52.8 & 54.4 \\
TimeChat-Online~\cite{Yao2025timechatonline} & Qwen2.5-VL-7B & 69.8 & 48.6 & 64.7 & 44.9 & 68.3 & 55.4 & 58.6 & 53.9 & 62.8 & 9.1 & 41.9 & 32.5 & 36.5 & 40.0 & 36.3 & 45.6 \\
StreamForest~\cite{Zeng2025streamforest} & Qwen2-VL-7B & 68.5 & 53.2 & 71.6 & 47.8 & 65.4 & 60.9 & 61.2 & 58.9 & 64.9 & 32.3 & 52.0 & 32.8 & \underline{70.6} & 57.1 & 53.5 & 55.6 \\
StreamBridge~\cite{Wang2025streambridge} & Qwen2-VL-7B & 85.2 & 67.9 & 75.0 & 52.3 & 70.3 & 72.3 & 70.5 & -- & -- & -- & -- & -- & -- & -- & -- & -- \\
Em-Garde~\cite{Zheng2026emgarde} & Qwen2.5-VL-7B & 76.5 & 61.5 & 65.5 & 47.2 & 70.3 & 57.1 & 63.0 & 48.2 & 63.5 & \underline{45.2} & 52.2 & -- & -- & -- & -- & -- \\
\midrule
\multicolumn{18}{O}{\textit{Training-free streaming methods}} \\
ReKV~\cite{Di2025rekv} & Qwen3-VL-8B & 81.2 & 63.3 & 74.1 & 59.0 & 73.3 & 64.1 & 69.2 & 55.6 & 64.2 & 14.5 & 44.8 & \underline{40.3} & 63.1 & 50.8 & 51.4 & 55.1 \\
StreamKV~\cite{Chen2026streamkv} & Qwen3-VL-8B & 80.5 & 67.0 & 77.6 & 59.0 & \underline{74.3} & 66.3 & 70.8 & 59.3 & 66.2 & 19.4 & 48.3 & 39.4 & 63.0 & 49.6 & 50.7 & 56.6 \\
HERMES~\cite{Zhang2026hermes} & Qwen3-VL-8B & 87.9 & 74.3 & 79.3 & 56.2 & 70.3 & 71.7 & 73.3 & 55.6 & \textbf{67.6} & 24.7 & 49.3 & -- & -- & -- & -- & -- \\
SimpleStream~\cite{Shen2026simplestream} & Qwen3-VL-8B & \textbf{94.0} & \underline{84.4} & \underline{80.2} & \underline{64.0} & \textbf{75.3} & \textbf{81.5} & \underline{79.9} & 51.9 & 58.1 & \textbf{52.1} & \underline{54.0} & -- & -- & -- & -- & -- \\
Response-G1~\cite{Ma2026responseg1} & Qwen3-VL-8B & 90.6 & 74.3 & 75.9 & 59.6 & 69.3 & 71.7 & 73.6 & 55.6 & \underline{66.9} & 33.9 & 52.1 & \textbf{41.9} & \textbf{71.1} & 61.7 & \underline{58.2} & \underline{61.3} \\
BiSeek (ours) & Qwen2-VL-7B & 86.6 & 71.6 & 79.3 & 56.7 & 69.3 & \underline{77.7} & 73.5 & \underline{60.3} & 54.1 & 39.3 & 51.2 & 27.9 & 61.5 & \textbf{77.1} & 55.5 & 60.1 \\
BiSeek (ours) & Qwen3-VL-8B & \underline{92.6} & \textbf{90.8} & \textbf{84.5} & \textbf{69.7} & \textbf{75.3} & \underline{77.7} & \textbf{81.8} & \textbf{65.7} & 63.5 & 35.0 & \textbf{54.7} & \underline{40.3} & \textbf{71.1} & \underline{73.3} & \textbf{61.6} & \textbf{66.0} \\
    \bottomrule
  \end{tabular}}
  \label{tab:ovo}
\end{table*}

\noindent\textbf{StreamArena:}
StreamArena answers are judged by gpt-oss-120b~\cite{OpenAI2025gptoss} with the same prompt for every method.
As shown in \Cref{tab:sa}, BiSeek achieves the highest score on all three tracks.
On RTP, BiSeek scores 30.0 against 22.8 for SimpleStream, which answers from recent frames alone, so retrieved past segments help even when the query concerns the current scene.
On HR, the retrieval index serves as long-term memory over hour-long videos: BiSeek leads on every layer with evidence more than five minutes back and scores 13.7 beyond 30\,min, against at most 10.4.
On Pro, trained models mistime most responses once the event is not imminent: for events 30\,s to four minutes after the query, they score at most 8.8, against 17.5 for BiSeek.
With Qwen2.5-VL-7B, the backbone of Em-Garde and TimeChat-Online, BiSeek still exceeds every baseline on all three tracks.

\noindent\textbf{StreamingBench:}
In \cref{tab:sb}, BiSeek reaches 83.6 on RT and 54.3 on CU, the highest among the compared methods.
With the same Qwen3-VL-8B, SimpleStream answers from the four most recent frames and scores 80.5, and HERMES, which manages the model's key-value cache as a hierarchical memory, scores 81.3 at 2\,fps, while BiSeek samples at 1\,fps.
On PO, BiSeek scores 47.6, second to ViSpeak-s3 (50.0), which is fine-tuned on proactive feedback data.
With Qwen2-VL-7B, BiSeek still reaches 80.3 on RT, above every trained streaming model.

\noindent\textbf{OVO-Bench:}
In \cref{tab:ovo}, BiSeek obtains the highest Overall score and the best average in each of the three categories.
Its Qwen2-VL-7B version scores 60.1 Overall, above every trained streaming model.
With the same Qwen3-VL-8B, Response-G1 scores 58.2 on FAR and 73.6 on RT, against 61.6 and 81.8 for BiSeek.

\begin{figure*}[t]
  \centering
  \includegraphics[width=\textwidth]{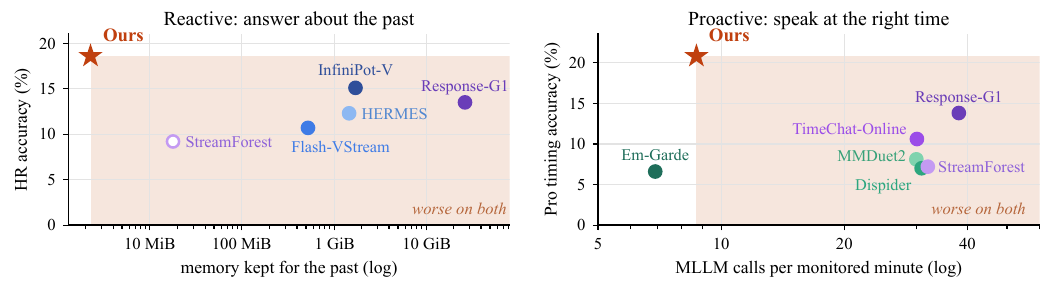}
  \caption{%
    Accuracy against cost on StreamArena.
    \emph{Left:} HR accuracy against the memory kept for the past, model weights excluded: the mean size of BiSeek's retrieval index when a query arrives and the measured GPU memory of the other methods; the hollow marker is derived from StreamForest's memory cap.
    \emph{Right:} Pro timing accuracy against MLLM calls per monitored minute.
    Purple methods handle both regimes, blue ones only reactive and green ones only proactive queries; the shaded region is worse than BiSeek on both axes.}
  \label{fig:efficiency}
\end{figure*}

\begin{figure*}[t]
  \centering
  \includegraphics[width=\textwidth]{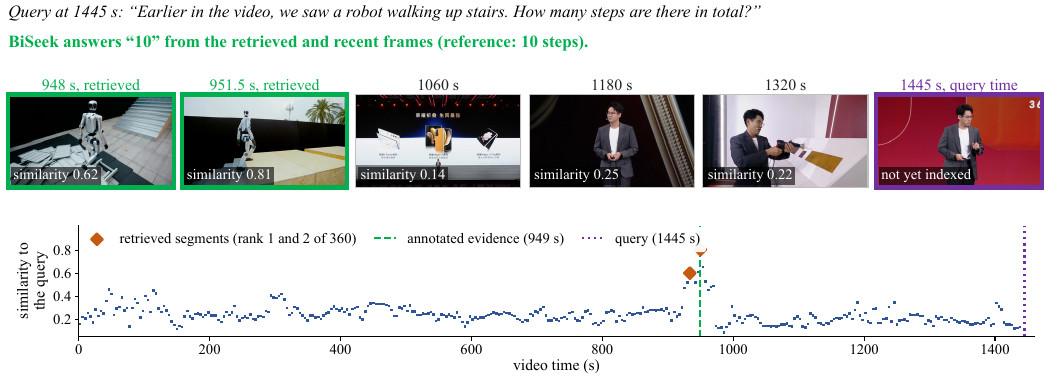}
  \caption{%
    A reactive StreamArena HR query.
    The plot shows the similarity between the query and every indexed segment when the query arrives; each frame is labelled with the similarity of its segment.}
  \label{fig:case_reactive}
\end{figure*}

\begin{figure*}[t]
  \centering
  \includegraphics[width=\textwidth]{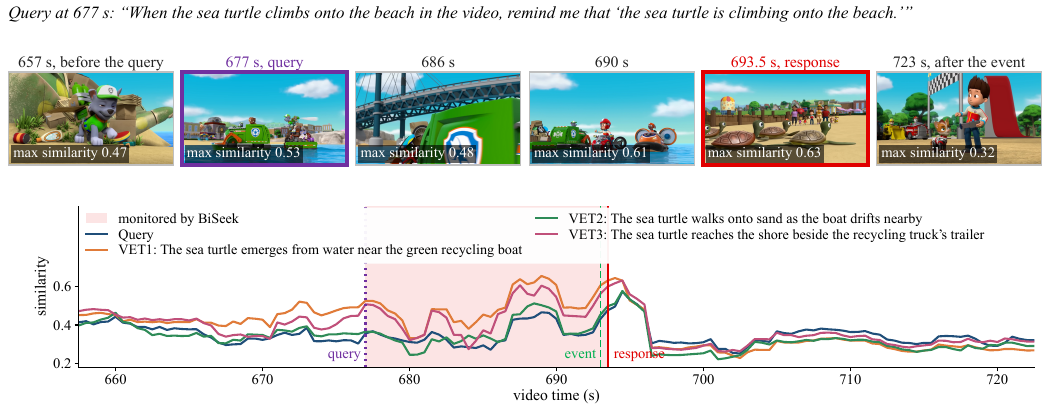}
  \caption{%
    A proactive StreamArena Pro query.
    The plot shows the similarity of the query and its three \VETs{} to the latest segment, recomputed offline with the archived \VETs{}; BiSeek monitors only the shaded interval, and the scores outside it are shown for reference.}
  \label{fig:case_proactive}
\end{figure*}

\subsection{Ablation Studies}
\label{sec:ablation}

\begin{table}[t]
  \caption{%
    Replacing the MLLM.}
  \centering
  \footnotesize
  \setlength{\tabcolsep}{3.2pt}
  \begin{tabular}{@{}lcccccc@{}}
    \toprule
    & \multicolumn{2}{c}{StreamArena} & \multicolumn{2}{c}{StreamingBench} & \multicolumn{2}{c}{OVO-Bench} \\
    \cmidrule(lr){2-3} \cmidrule(lr){4-5} \cmidrule(lr){6-7}
    MLLM $M$ & HR & Pro & RT & PO & RT+BT & FAR \\
    \midrule
    Qwen2-VL-7B~\cite{Wang2024qwen2vl} & 16.6 & 8.4 & 80.3 & 44.0 & 62.4 & 55.5 \\
    Qwen2.5-VL-7B~\cite{Bai2025qwen25vl} & 16.0 & 15.9 & 83.3 & 44.8 & 58.9 & 51.7 \\
    Qwen3-VL-8B~\cite{Bai2025qwen3vl} & \textbf{18.8} & \textbf{20.3} & \textbf{83.6} & \textbf{47.6} & \textbf{68.3} & \textbf{61.6} \\
    \bottomrule
  \end{tabular}
  \label{tab:abl_backbone}
\end{table}

\noindent\textbf{MLLM:}
\Cref{tab:abl_backbone} replaces $M$ while keeping $E$ and every constant.
With Qwen2-VL-7B or Qwen2.5-VL-7B, BiSeek still exceeds every trained streaming model built on the same MLLM on all six measures.
The MLLM matters most on StreamArena Pro, where it also generates the \VETs{}: Pro rises from 8.4 with Qwen2-VL-7B to 20.3 with Qwen3-VL-8B.
HR varies within 2.8 points, and its limit lies in answering rather than in retrieval: even given the annotated evidence frames, Qwen3-VL-8B scores only 30.8 (\cref*{tab:supp_reactive_targets} of the supplementary material).

\begin{table}[t]
  \caption{%
    Ablations in both directions, each changing one choice of BiSeek, which uses the query only for reactive queries and the query with \VETs{} for proactive ones.
    Cov.: queries with the annotated evidence within $\pm$4\,s of the frames shown (\%); Time: model time per query (s); Index: embedder time to index one hour of video (s); No cand.: queries without any candidate (\%).
    $^\ast$With $d = 0.015$.}
  \centering
  \footnotesize
  \setlength{\tabcolsep}{3.8pt}
  \begin{tabular}{@{}lcccccc@{}}
    \toprule
    & \multicolumn{4}{c}{StreamArena HR} & \multicolumn{2}{c}{StreamingBench PO} \\
    \cmidrule(lr){2-5} \cmidrule(l){6-7}
    Setting & Acc. & Cov. & Time & Index & Acc. & No cand. \\
    \midrule
    \multicolumn{7}{A}{\textit{Change the targets}} \\
    Query only & 18.8 & 30.2 & 3.0 & 393 & 38.8 & 36.8 \\
    Query + \VETs{} & 15.1 & 21.9 & 7.5 & 393 & 47.6 & 19.6 \\
    \multicolumn{7}{A}{\textit{Change the embedder}} \\
    GME~\cite{Zhang2025gme} & 17.2 & 29.5 & 3.2 & 1,463 & 43.6 & 20.0 \\
    Ops-MM~\cite{Team2025opsmmembedding} & 18.2 & 29.8 & 3.0 & 1,502 & 41.2 & 25.2 \\
    CLIP ViT-L/14~\cite{Radford2021clip} & 14.1 & 17.3 & \textbf{2.9} & \textbf{234} & 32.0$^\ast$ & 32.0 \\
    \multicolumn{7}{A}{\textit{Respond without the MLLM}} \\
    Readiness matching & -- & -- & -- & -- & 10.0 & 0.0 \\
    Detection only & -- & -- & -- & -- & 43.2 & 19.6 \\
    \midrule
    Ours & \textbf{18.8} & \textbf{30.2} & 3.0 & 393 & \textbf{47.6} & 19.6 \\
    \bottomrule
  \end{tabular}
  \label{tab:abl_design}
\end{table}

\noindent\textbf{\VETs{}:}
In \cref{tab:abl_design}, using the query alone as the target of a proactive query lowers PO from 47.6 to 38.8 and leaves 36.8\% of the queries without any candidate: such a query states a condition without describing its visual evidence, which the \VETs{} supply.
For reactive queries, adding \VETs{} instead lowers HR from 18.8 to 15.1 and coverage from 30.2 to 21.9\%, at 2.5 times the model time per query.
A reactive query already names what its evidence shows, and \VETs{} written from the most recent frames describe the current scene and distract retrieval from the past evidence (\cref*{tab:supp_reactive_targets} of the supplementary material).

\noindent\textbf{Embedder and detection:}
BiSeek also works with other embedders such as GME and Ops-MM, which are built on MLLMs, and the contrastive image--text model CLIP ViT-L/14.
PO follows the capability of the embedder, from CLIP through the two earlier MLLM-based embedders to Qwen3-VL-Embedding at 47.6, so BiSeek gains directly from a stronger embedder.
HR varies less: the three MLLM-based embedders lie within 1.6 points of each other, and only CLIP falls clearly behind at 14.1.
The time per query stays near 3\,s with every embedder, since the MLLM dominates it, whereas indexing an hour of video takes Qwen3-VL-Embedding 393\,s, about a quarter of the time of GME and Ops-MM.
Detection alone is already strong: responding at the first candidate without asking the MLLM reaches 43.2, above most baselines in \cref{tab:sb}.
Readiness matching, which instead lets $E$ match each step against two statements on whether the evidence has been observed, chooses the positive one at 97\% of the steps and scores only 10.0 (\cref*{tab:supp_readiness} of the supplementary material).

\begin{table}[t]
  \caption{%
    StreamArena HR against the span of the index (2\,fps, 4\,s segments).
    $^\ast$Mean size when a query arrives.}
  \centering
  \footnotesize
  \setlength{\tabcolsep}{5.5pt}
  \begin{tabular}{@{}lccccccc@{}}
    \toprule
    Span & $N$ & Index & All & L1 & L2 & L3 & L4 \\
    \midrule
    64\,s & 16 & 64\,KiB & 7.9 & 13.8 & 9.1 & 4.9 & 2.7 \\
    512\,s & 128 & 512\,KiB & 12.9 & 18.8 & 18.5 & 5.4 & 4.4 \\
    2048\,s & 512 & 2\,MiB & 17.7 & 19.3 & 22.4 & \textbf{20.7} & 4.4 \\
    4096\,s & 1024 & 4\,MiB & 19.3 & 19.3 & \textbf{23.0} & 18.5 & \textbf{13.2} \\
    Unbounded & -- & 2.27\,MiB$^\ast$ & \textbf{19.5} & \textbf{20.4} & 22.7 & 19.0 & \textbf{13.2} \\
    \bottomrule
  \end{tabular}
  \label{tab:abl_span}
\end{table}

\noindent\textbf{Index span:}
\Cref{tab:abl_span} bounds the index while keeping everything else fixed, and the accuracy of each layer follows whether its evidence is still in the index.
A 64\,s index holds almost none of the evidence, most of which lies minutes back, and is low on every layer.
A 512\,s index reaches into L2 (5--15\,min) but no further, so its accuracy collapses on L3 and L4.
A 2048\,s index covers L3 (15--30\,min) and scores 20.7 there, but holds only 11.9\% of the L4 evidence and scores 4.4 on it, while a 4096\,s index holds 83.8\% of that evidence and recovers 13.2, level with the unbounded index.
Retrieval therefore brings back the evidence itself whenever the index still holds it, and the unbounded index averages only 2.27\,MiB when a query arrives.

\subsection{Efficiency}
\label{sec:efficiency}

\begin{table}[t]
  \caption{%
    Monitoring cost on StreamArena Pro.
    Pro timing: accuracy on timing alone, \ie, responses within the annotated window, whereas \cref{tab:sa} also judges the content; Calls / correct: MLLM calls per correctly timed response; Time: model time per second of monitored video.}
  \centering
  \footnotesize
  \setlength{\tabcolsep}{7pt}
  \begin{tabular}{@{}lccc@{}}
    \toprule
    Method & Pro timing & Calls / correct & Time (ms) \\
    \midrule
    Em-Garde~\cite{Zheng2026emgarde} & 6.6 & 116.9 & 482.1 \\
    TimeChat-Online~\cite{Yao2025timechatonline} & 10.6 & 1,555.4 & \textbf{222.7} \\
    StreamForest~\cite{Zeng2025streamforest} & 7.2 & 219.0 & 446.1 \\
    Response-G1~\cite{Ma2026responseg1} & 13.8 & 1,199.6 & 1,643.3 \\
    Dispider~\cite{Qian2025dispider} & 7.0 & 443.6 & 1,617.0 \\
    MMDuet2~\cite{Wang2026mmduet2} & 8.1 & 768.5 & 4,346.1 \\
    BiSeek (ours) & \textbf{20.8} & \textbf{116.5} & 402.1 \\
    \bottomrule
  \end{tabular}
  \label{tab:cost}
\end{table}

All efficiency measurements are taken on a single A100.
In \cref{fig:efficiency}, the retrieval index of BiSeek averages 2.27\,MiB when a query arrives, about 8 times smaller than the memory of StreamForest and four orders of magnitude smaller than that of Response-G1, and BiSeek still answers from original frames because the vectors point into the stored video.
For proactive queries, methods that ask an MLLM whether to respond make 30 to 38 calls per minute on a fixed schedule, while BiSeek calls it only at selected moments.
\Cref{tab:cost} shows that BiSeek needs the fewest MLLM calls per correct response and the scheduled methods two to thirteen times as many.
Response-G1, Dispider and MMDuet2 also spend more than one second of model time per second of video, excluding frame decoding, so they fall behind a live stream.

\subsection{Qualitative Results}
\label{sec:qualitative}

\Cref{fig:case_reactive,fig:case_proactive} show one reactive and one proactive case.
In \cref{fig:case_reactive}, the query is asked at 1445\,s about a staircase seen eight minutes earlier.
The segment holding the annotated evidence scores 0.81 and ranks first among the 360 indexed segments, while the unrelated scenes of the product launch that follows score mostly between 0.1 and 0.3, and the MLLM answers ten steps from the retrieved frames.
In \cref{fig:case_proactive}, the query and its three \VETs{} rise together when the turtles reach the sand, where BiSeek responds within the annotated window, and they stay well below that peak before the query arrives and after the event.
VET1 and VET3 already rise when the boat appears a few seconds earlier, which is why BiSeek asks the MLLM at every candidate before responding.

\section{Conclusion}
\label{sec:conclusion}

We presented BiSeek, a training-free framework in which one frozen multimodal embedder finds the evidence for both reactive and proactive streaming queries.
A reactive query is matched directly against an index of past segments, whereas a proactive query is first complemented with \VETs{}, and a rise in their similarity to the incoming segments selects the moments at which the MLLM answers.
BiSeek achieves the best overall results on three streaming benchmarks, with a retrieval index of a few megabytes and far fewer MLLM calls than methods that ask on a fixed schedule.
Once retrieval brings the evidence back, reactive accuracy is limited by the answering MLLM, so further gains can lie in stronger MLLMs rather than more elaborate memory.
The \VETs{} are generated once and stay fixed, and revising them as the stream unfolds is a natural next step.

{
    \small
    \bibliographystyle{ieeenat_fullname}
    \bibliography{main}
}

\clearpage
\maketitlesupplementary

\appendix

\section{Benchmarks}
\label{sec:supp_bench}

\paragraph{StreamingBench.}
StreamingBench~\cite{Lin2024streamingbench} contains 2,500 Real-Time Visual Understanding (RT) queries over ten tasks: object perception (OP), causal reasoning (CR), clips summarization (CS), attribute perception (ATP), event understanding (EU), text-rich understanding (TR), prospective reasoning (PR), spatial understanding (SU), action perception (ACP) and counting (CT).
Contextual Understanding (CU) adds anomaly context understanding (ACU), misleading context understanding (MCU), sequential question answering (SQA) and Proactive Output (PO), with 250 queries each.
A PO response is correct only if it is issued within 2\,s of the annotated time.
We omit the 1,000 Omni-Source queries, which depend on audio that neither of our models receives, everywhere except in the comparison of answering policies (\cref{tab:abl_policy}).

\paragraph{OVO-Bench.}
OVO-Bench~\cite{Li2025ovobench} asks 1,468 reactive queries in Real-Time Visual Perception (RT: OCR, ACR, ATR, STU, FPD and OJR) and Backward Active Tracing (BT: EPM, ASI and HLD).
Forward Active Responding (FAR) probes the model repeatedly as the video plays, with 698 probes for REC, 629 for SSR and 240 for CRR.
A category average is the unweighted mean of its tasks, and Overall is the mean of the three category averages.

\paragraph{StreamArena.}
StreamArena~\cite{Zhang2026streamarena} contains 243 videos with an average length of 88.8 minutes.
We use its three video tracks: real-time perception (RTP, 263 queries), historical retrospection (HR, 877) and proactive interaction (Pro, 774).
HR layers group queries by how far back the evidence lies, from at most 5 minutes (L1) to more than 30 minutes (L4); Pro layers group them by how long after the query the event occurs, from at most 30\,s (L1) to more than 4 minutes (L3).
Only the first utterance of a Pro response is scored, and it must start within $[-0.5, +2.0]$\,s of the reference time; a method may wait at most 600\,s.

\section{Evaluation and Baselines}
\label{sec:supp_eval}

\paragraph{Judge.}
StreamArena answers are open-ended.
We judge them with gpt-oss-120b~\cite{OpenAI2025gptoss} run locally, with one prompt for every method, and therefore rerun every StreamArena baseline instead of copying the benchmark paper, which uses a different judge.

\paragraph{Reproduction.}
Our evaluation reproduces SimpleStream on StreamingBench RT at 80.51 against its published 80.59, Dispider on OVO-Bench within 0.16 on every category, and ten of the twelve OVO-Bench tasks of ViSpeak-s2 exactly.
With their official code at 1\,fps, ReKV and StreamKV reach 69.6 and 72.0 on StreamingBench RT, against the 69.1 and 71.0 published at 0.5\,fps.
That code supports only LLaVA-OV-7B, so we port both methods to Qwen3-VL-8B, our MLLM, by rearranging its three-dimensional rotary positions; without window and top-$k$ limits, the port reproduces the native Qwen3-VL forward pass token by token.
All ReKV and StreamKV results in \cref{tab:sb,tab:ovo} come from these ports.
For Em-Garde on StreamingBench we list our own runs, which also give its subtask scores: 75.8 on RT and 37.2 on PO, against the published 76.7 and 38.0.

\paragraph{Aggregation.}
ViSpeak reports OVO-Bench only for its stage-2 model, so the ViSpeak-s3 results in \cref{tab:ovo} are our own measurement.
InfiniPot-V reports only category scores on OVO-Bench, and its printed average (53.6) differs slightly from the mean of its three categories (53.8); we omit its single StreamingBench score, whose split is not named.
All tables round to one decimal.
For TimeChat-Online on StreamingBench we list its published results with 44.2\% of the visual tokens dropped.
HERMES reports StreamingBench RT and OVO-Bench RT and BT results with several backbones; we list its Qwen3-VL-8B results (a cache of 4K tokens, 2\,fps), which share our MLLM.
Its OVO-Bench Overall is left empty because it reports no FAR results.

\paragraph{Frame sampling.}
BiSeek samples every benchmark at 1\,fps, and so do our ports of ReKV and StreamKV.
Every other baseline keeps the frame sampling of its paper or release.
On StreamingBench, for example, HERMES and Em-Garde report their results at 2\,fps.
On StreamArena we run HERMES and InfiniPot-V with Qwen3-VL-8B, our MLLM; the OVO-Bench results of InfiniPot-V are its published ones with Qwen2.5-VL-7B.

\paragraph{Rows not reported.}
The StreamingBench and OVO-Bench numbers published for Flash-VStream belong to its earlier release, not the Qwen2-VL checkpoint we run on StreamArena, so we omit them.
Em-Garde reports OVO-Bench FAR only with its own event-level F1, which is not comparable with the official accuracy.
StreamForest and TimeChat-Online are run with their default frame counts (32 and 64); the larger counts in their papers exceeded the 48\,GB of GPU memory on many hour-long HR queries.
VideoLLM-online scores almost zero on every StreamArena track and is left out of \cref{tab:sa}; Dispider produces no usable response text on Pro, so it is compared there on timing alone (7.0, \cref{tab:cost}), and MMDuet2 is run with its own 180\,s waiting limit.
The monitoring cost in \cref{tab:cost} is measured on a 60-query subset of Pro, on which one Response-G1 run failed, leaving 59 queries for that method.

\paragraph{Reference policies on StreamArena.}
Answering from the query text alone, with the same Qwen3-VL-8B, scores 8.7 on RTP and 10.0 on HR (13.8, 10.6, 8.2 and 7.1 on L1--L4).
Two of the nine HR baselines in \cref{tab:sa} score at or below answering from the query alone.
Answering from eight frames sampled uniformly over the whole history scores 25.1 on RTP and 10.8 on HR.
On Pro, the best fixed response delay, tuned on the test queries, reaches 4.5 in accuracy on both timing and content and 5.2 in timing accuracy.

\section{Implementation Details}
\label{sec:supp_impl}

\begin{table}[t]
  \caption{%
    Settings of BiSeek.
    SB, OVO and SA denote StreamingBench, OVO-Bench and StreamArena.}
  \label{tab:config}
  \centering
  \footnotesize
  \setlength{\tabcolsep}{4pt}
  \begin{tabular}{@{}lc@{}}
    \toprule
    Setting & Value \\
    \midrule
    \multicolumn{2}{@{}l}{\textit{Shared by all benchmarks}} \\
    Sampling rate & 1\,fps \\
    Segment length $L_{\mathrm{r}}$ / $L_{\mathrm{p}}$ (frames) & 4 / 2 \\
    Retrieved segments & 2 \\
    Retrieved / recent answer frames & 4 / 4 \\
    Targets $K$ (query + \VETs{}) & 1 + 3 \\
    Rise threshold $d$, lookback $\tau$ & 0.03, 1\,s \\
    \midrule
    \multicolumn{2}{@{}l}{\textit{Proactive, set per benchmark: SB / OVO / SA}} \\
    Frames for \VET{} generation & 3 / 5 / 5 \\
    Proactive answer prompt & generic / task / task \\
    \bottomrule
  \end{tabular}
\end{table}

\Cref{tab:config} lists the settings of BiSeek.
Both models run in bf16 with FlashAttention-2.
Every benchmark uses the same reactive configuration: one vector per segment of four frames in an unbounded index.
The four historical frames are divided equally among the retrieved segments, and each segment contributes frames at evenly spaced positions, so $H$ holds the first and last frame of each of the two segments, in temporal order.
For proactive queries, a candidate is dropped as a duplicate when its segment has a cosine similarity of at least 0.8 with that of the last candidate and less than 5\,s have passed.
An answering window lasts 2\,s, in which the MLLM is asked once per second from the latest three frames.
Whether a proactive query ends with its first response follows from the task definition.
StreamingBench PO, StreamArena Pro and the CRR task of OVO-Bench ask for one response, so the query ends with it.
The SSR task of OVO-Bench asks for the current step throughout the video, so the query stays registered and its answer changes only when a later answering window returns a different one.
The REC task of OVO-Bench asks for a running count, which candidate selection does not address, and we answer it by letting the MLLM count new occurrences in consecutive intervals.
Accuracy runs are sharded over several GPUs, which does not change any output, and all efficiency measurements use a single A100.

\paragraph{\VET{} generation prompt.}
At registration the MLLM receives the latest three or five frames (\cref{tab:config}), each preceded by the line ``Referent-identification context only; do not describe the current frame as future evidence:'', followed by the prompt below, where the query replaces \textit{query}.
StreamingBench PO and StreamArena Pro use the task line shown.
The SSR and CRR tasks of OVO-Bench replace it with ``Cover complementary visible changes that identify the step's start, completion or result, and stopping state.'' and ``Cover distinct plausible future events or visible outcomes that could reveal the unknown answer.''
The three generated \VETs{} follow the query itself, $p_1 = q$.

\begin{center}
\fbox{\parbox{0.94\columnwidth}{\footnotesize
Generate exactly 3 complementary future visual retrieval queries.\\
Target: \textit{query}\\
Task: Cover complementary future views, transitions, or visible results of the exact target condition.\\
A separate deterministic query already preserves the target, so do not merely repeat it.
Use the supplied frames only to identify referenced people or objects.
Describe future evidence, not an action or state already visible in those frames.
Optimize coverage: the 3 queries should retrieve different useful moments, and a later verifier will reject false matches.
Preserve target-specific people, objects, numbers, colors, relations, order, and completion conditions whenever they distinguish the event.
Do not invent a timestamp.
Return exactly 3 JSON strings, normally 8-18 words each.}}
\end{center}

\section{Design Choices}
\label{sec:supp_design}

This section reports the alternatives we considered for the frame rate, how the embedder encodes the latest segment, the query anchor among the \VETs{}, the retrieval targets and depth of reactive queries and the reactive answering policy, all with Qwen3-VL-Embedding-2B and, unless stated otherwise, Qwen3-VL-8B.

\subsection{Frame Rate in Reactive Answering}
\label{sec:supp_fps}

\begin{table}[t]
  \caption{%
    Reactive accuracy against frame rate and answering policy.
    CU is the mean of ACU, MCU and SQA, without the proactive PO.
    The index is unbounded in every row.
    $^\ast$Our setting.}
  \label{tab:supp_fps}
  \centering
  \footnotesize
  \setlength{\tabcolsep}{3.4pt}
  \begin{tabular}{@{}llccccc@{}}
    \toprule
    & & \multicolumn{2}{c}{StreamingBench} & \multicolumn{3}{c}{OVO-Bench} \\
    \cmidrule(lr){3-4} \cmidrule(lr){5-7}
    Rate & Retrieval & RT & CU & RT & BT & RT+BT \\
    \midrule
    1\,fps & on request & 83.7 & 62.4 & 81.8 & 53.4 & 67.6 \\
    1\,fps & always$^\ast$ & 83.6 & 56.5 & 81.8 & 54.7 & 68.3 \\
    2\,fps & on request & 83.2 & 61.6 & 83.4 & 54.5 & 69.0 \\
    2\,fps & always & 83.9 & 60.7 & 81.6 & 55.3 & 68.5 \\
    \bottomrule
  \end{tabular}
\end{table}

\Cref{tab:supp_fps} varies the frame rate of the reactive path.
With an unbounded index in both cases, doubling the rate changes StreamingBench RT accuracy by at most half a point under either policy and raises its CU accuracy from 56.5 to 60.7 when BiSeek always retrieves.
On OVO-Bench it adds 1.4 points to RT+BT with retrieval on request and 0.2 when BiSeek always retrieves.
We keep 1\,fps, which halves the number of frames the embedder encodes.

\subsection{Segment Encoding and Frame Rate in Candidate Selection}
\label{sec:supp_cache}

\begin{table}[t]
  \caption{%
    StreamingBench PO with two encodings of the latest segment, two frame rates and two MLLMs.
    Sel. only: responding at the first candidate without the MLLM.
    $^\ast$Our setting.}
  \label{tab:supp_cache}
  \centering
  \footnotesize
  \setlength{\tabcolsep}{2.6pt}
  \begin{tabular}{@{}lllcccc@{}}
    \toprule
    MLLM $M$ & Encoding & Rate & PO & Sel. only & $E$ steps & $M$ calls \\
    \midrule
    \multirow{4}{*}{Qwen3-VL-8B} & Ours$^\ast$ & 1\,fps & 47.6 & 43.2 & 2,467 & 785 \\
    & KV cache & 1\,fps & 47.2 & 36.0 & 2,369 & 1,007 \\
    & Ours & 2\,fps & 52.8 & 45.2 & 4,558 & 888 \\
    & KV cache & 2\,fps & 56.8 & 36.0 & 4,766 & 1,100 \\
    \midrule
    \multirow{4}{*}{Qwen2-VL-7B} & Ours & 1\,fps & 44.0 & 43.8 & 1,851 & 558 \\
    & KV cache & 1\,fps & 33.6 & 31.2 & 1,458 & 622 \\
    & Ours & 2\,fps & 45.6 & 44.4 & 3,277 & 559 \\
    & KV cache & 2\,fps & 40.8 & 37.6 & 3,123 & 606 \\
    \bottomrule
  \end{tabular}
\end{table}

Averaging the frame embeddings of a segment instead of encoding its frames jointly lowers PO from 47.6 to 30.8 and leaves 43.6\% of the queries without a candidate (\cref{tab:supp_embedder}), a larger drop than any single change in \cref{tab:abl_design}.

\Cref{tab:supp_cache} varies how the embedder encodes the latest segment and how often it does so, with two MLLMs.
Ours encodes the frames of the latest segment jointly at every step and computes the visual features of each frame only once, whereas the variant with a KV cache keeps an incremental key-value cache of the embedder's decoder and adds only the newest frame at each step.
Embedder steps ($E$ steps) and MLLM calls ($M$ calls) are totals over the 250 queries, including \VET{} generation.
The variant with a KV cache is cheaper per step, but selection alone falls from 43.2 to 36.0 at 1\,fps and from 45.2 to 36.0 at 2\,fps with Qwen3-VL-8B, and from 43.8 to 31.2 and from 44.4 to 37.6 with Qwen2-VL-7B.
Its accuracy therefore rests on the MLLM's answers at the candidates.
With Qwen3-VL-8B, these answers add 11.2 and 20.8 points to the variant with a KV cache at 1 and 2\,fps, against 4.4 and 7.6 for ours, and the variant calls the MLLM 28\% and 24\% more often, which raises the calls per correct answer from 6.6 to 8.5 at 1\,fps.
Its 4.0-point lead at 2\,fps is thus bought with MLLM calls.
With Qwen2-VL-7B, the MLLM's answers add at most 3.2 points under either encoding, so the weaker selection carries into the final accuracy: ours leads by 10.4 points at 1\,fps and 4.8 at 2\,fps, with 5.1 instead of 7.4 MLLM calls per correct answer at 1\,fps.
Doubling the frame rate raises PO by 5.2 points with ours and Qwen3-VL-8B but by only 1.6 with Qwen2-VL-7B, at almost twice the embedder steps.
We keep our encoding, whose selection holds up on its own with both MLLMs, at 1\,fps, where the embedder scores 3.0 segments per second against one arriving frame per second and therefore runs in real time with margin.

\subsection{Query Anchor}
\label{sec:supp_anchor}

\begin{table}[t]
  \caption{%
    StreamingBench PO with the query and three \VETs{} as targets (ours) and with four \VETs{} generated by the MLLM, at 1\,fps.}
  \label{tab:supp_anchor}
  \centering
  \footnotesize
  \setlength{\tabcolsep}{5pt}
  \begin{tabular}{@{}lccc@{}}
    \toprule
    MLLM $M$ & Query kept & All generated & Gain \\
    \midrule
    Qwen2-VL-7B & 44.0 & 30.4 & 13.6 \\
    Qwen2.5-VL-7B & 44.8 & 34.8 & 10.0 \\
    Qwen3-VL-8B & 47.6 & 44.0 & 3.6 \\
    \bottomrule
  \end{tabular}
\end{table}

\Cref{tab:supp_anchor} removes the query from the target set while keeping four targets, so the MLLM writes all of them.
Keeping the query adds 3.6 points with Qwen3-VL-8B, 10.0 with Qwen2.5-VL-7B and 13.6 with Qwen2-VL-7B, so the anchor matters most when the MLLM that writes the targets is less capable.
On StreamArena Pro the same change costs 1.4 points of accuracy on timing and content with Qwen3-VL-8B (\cref{tab:supp_verification}).

\begin{table}[t]
  \caption{%
    Target sets for proactive queries on StreamingBench PO with Qwen3-VL-8B.
    Candidates: candidates opened over the 250 queries; No cand.: queries without any candidate (\%).}
  \label{tab:supp_targets}
  \centering
  \footnotesize
  \setlength{\tabcolsep}{5pt}
  \begin{tabular}{@{}lccc@{}}
    \toprule
    Targets & PO & Candidates & No cand.\\
    \midrule
    Query only & 38.8 & 187 & 36.8 \\
    First generated \VET{} only & 33.2 & 163 & 44.4 \\
    All four generated, no query & 44.0 & 276 & 22.0 \\
    \VETs{} of another query & 37.2 & 245 & 30.0 \\
    Query and three \VETs{} (ours) & \textbf{47.6} & 268 & \textbf{19.6} \\
    \bottomrule
  \end{tabular}
\end{table}

\Cref{tab:supp_targets} compares further target sets with Qwen3-VL-8B.
Keeping only the first generated \VET{} lowers PO to 33.2, so combining the query with complementary targets outperforms both the query alone and the tested variants with a single target.
\VETs{} written for another query open almost as many candidates as ours but reach only 37.2, so selection then admits candidates at the wrong moments.

\subsection{Retrieval Targets and Depth for Reactive Queries}
\label{sec:supp_reactive_targets}

\begin{table}[t]
  \caption{%
    StreamArena HR with different retrieval targets, depths $k$ and answering MLLMs.
    Cov.: queries whose evidence is shown to the MLLM (\%).
    $^\ast$Our setting; $^\dagger$written without frames.}
  \label{tab:supp_reactive_targets}
  \centering
  \footnotesize
  \setlength{\tabcolsep}{4pt}
  \begin{tabular}{@{}lccccc@{}}
    \toprule
    & & & \multicolumn{2}{c}{HR, answered by} & \\
    \cmidrule(lr){4-5}
    Retrieval targets & $k$ & Cov. & 8B & 35B & Time (s) \\
    \midrule
    \multicolumn{6}{@{}l}{\textit{Query only}} \\
    Query & 1 & 20.8 & 17.7 & 20.9 & 2.3 \\
    Query$^\ast$ & 2 & 30.2 & 18.8 & 21.7 & 3.0 \\
    Query & 3 & 34.2 & 19.3 & 24.4 & 3.8 \\
    Query & 4 & 39.5 & 20.5 & 25.1 & 4.5 \\
    Query & 5 & 42.3 & 21.0 & 25.3 & 5.4 \\
    \multicolumn{6}{@{}l}{\textit{Query and three \VETs{} written by}} \\
    Qwen3-VL-8B & 2 & 21.9 & 15.1 & 18.4 & 7.5 \\
    Qwen3-VL-8B$^\dagger$ & 2 & 28.7 & 18.5 & 21.9 & 5.0 \\
    Qwen3.5-35B-A3B$^\dagger$ & 2 & 30.7 & 18.5 & 22.3 & 28.0 \\
    Claude Sonnet 5.5$^\dagger$ & 2 & 32.6 & 19.8 & 23.4 & -- \\
    \midrule
    Evidence frames & -- & 97.7 & 30.8 & 36.0 & -- \\
    \bottomrule
  \end{tabular}
\end{table}

\Cref{tab:supp_reactive_targets} tests whether \VETs{}, which proactive queries rely on, also help reactive queries, and compares them with retrieving more segments for the query alone and with a stronger answering MLLM.
All rows rerun HR on one cached index.
A query counts as covered when an annotated evidence time lies within $\pm$4\,s of the recent frames or of a retrieved segment.
Each writer produces three \VETs{} per query, and a segment scores the mean of its similarities to the query and the three \VETs{}.
Qwen3.5-35B-A3B writes with thinking and answers without.
Time is the model time per query with Qwen3-VL-8B answering, including \VET{} generation and excluding frame decoding; Claude Sonnet 5.5 runs through an API and is not timed.
The last row hands the MLLM the frames within $\pm$2\,s of each annotated evidence time instead of retrieved ones, which a deployed system cannot do.

In the first \VET{} row, Qwen3-VL-8B writes from the query and the latest five frames, with the prompt of the proactive path reworded for earlier evidence: it asks for earlier views that would show the evidence and forbids repeating the query or guessing the answer.
These \VETs{} still often describe the scene on screen, and 21.9\% of the segments they retrieve lie within two minutes of the query, against 7.1\% for the query alone.
Coverage falls from 30.2 to 21.9\%, accuracy falls with both MLLMs, and the time per query more than doubles.
Written from the query alone, the \VETs{} no longer pull retrieval toward the present (6.9\% of their segments lie within two minutes), but they cover fewer queries than the query itself, 28.7 against 30.2\%, and leave the accuracy of Qwen3-VL-8B at 18.5.
HR queries already name what to look for, and 35\% of them ask about what was said or narrated, which no visual description captures.
Retrieving more segments for the query alone helps instead: $k = 4$ takes 4.5\,s per query, less than the 5.0\,s of \VETs{} written without frames, and raises coverage to 39.5\% and accuracy to 20.5, and $k = 5$ reaches 42.3\% and 21.0 in 5.4\,s.

Beyond coverage, accuracy is limited by the answering MLLM.
Deeper retrieval helps both MLLMs: from $k = 1$ to $k = 5$, coverage doubles from 20.8 to 42.3\%, and accuracy rises from 17.7 to 21.0 with Qwen3-VL-8B and from 20.9 to 25.3 with Qwen3.5-35B-A3B.
Qwen3-VL-8B at $k = 5$ thus only matches Qwen3.5-35B-A3B at $k = 1$, which sees the evidence of half as many queries.
Given the annotated evidence frames, which cover 97.7\% of the queries, Qwen3-VL-8B answers only 30.8\% of them correctly.
Qwen3.5-35B-A3B scores higher on the same frames in every row, 21.7 against 18.8 with the query alone and 36.0 against 30.8 on the evidence frames.
Stronger models also write somewhat better \VETs{}: coverage rises from 28.7\% with Qwen3-VL-8B to 30.7\% with Qwen3.5-35B-A3B and 32.6\% with Claude Sonnet 5.5, and the accuracy of Qwen3.5-35B-A3B from 21.9 to 22.3 and 23.4.
With Qwen3-VL-8B answering, even Claude's \VETs{} reach only 19.8, below $k = 4$, so the time that \VET{} generation takes is better spent on deeper retrieval; all other results keep $k = 2$.

\subsection{Answering Policy}
\label{sec:supp_policy}

\begin{table}[t]
  \caption{%
    Retrieval on request (Req.) against always retrieving (Alw., ours).
    StreamingBench: all 4,248 reactive queries, including the Omni-Source queries; OVO-Bench RT+BT: mean of the two category averages.
    Direct: queries that retrieval on request answers without retrieving (\%).
    Latency is the mean time from query to answer on one A100, including frame fetching.}
  \label{tab:abl_policy}
  \centering
  \footnotesize
  \setlength{\tabcolsep}{1.9pt}
  \begin{tabular}{@{}lccccccc@{}}
    \toprule
    & & \multicolumn{2}{c}{Accuracy} & \multicolumn{2}{c}{$M$ calls / q} & \multicolumn{2}{c}{Latency (s)} \\
    \cmidrule(lr){3-4} \cmidrule(lr){5-6} \cmidrule(lr){7-8}
    Benchmark & Direct & Req. & Alw. & Req. & Alw. & Req. & Alw.\\
    \midrule
    StreamingBench & 68.6 & 75.3 & 73.8 & 1.3 & 1.0 & 3.9 & 4.9 \\
    OVO-Bench RT+BT & 49.3 & 67.6 & 68.3 & 1.5 & 1.0 & 4.0 & 3.6 \\
    StreamArena HR & 5.2 & 18.5 & 18.8 & 2.0 & 1.0 & 8.5 & 6.0 \\
    StreamArena RTP & 22.4 & 30.4 & 30.0 & 1.8 & 1.0 & 7.6 & 6.1 \\
    \bottomrule
  \end{tabular}
\end{table}

\Cref{tab:abl_policy} compares always retrieving with retrieval on request, which shows the MLLM the recent frames first and retrieves only when the model asks for more evidence.
Accuracy differs by at most 0.4 points on the two StreamArena tracks and always retrieving leads by 0.7 on OVO-Bench, while on the reactive queries of StreamingBench, including Omni-Source, retrieval on request answers 68.6\% directly and leads by 1.5, mostly on contextual queries.
Encoding the query and scoring the index take only milliseconds, 49\,ms and 2\,ms per query on StreamingBench.
Fetching frames from the stored video costs about 0.2\,s per frame in our offline harness and grows with the number of frames sent to the MLLM, a cost both policies pay: 7.9 frames per query when always retrieving and 5.2 with retrieval on request on StreamingBench.
Always retrieving is therefore slower on StreamingBench, where it sends about four extra frames to queries that could have been answered directly, and faster on OVO-Bench and both StreamArena tracks, where retrieval on request spends a second MLLM call on half or more of the queries.
In a live deployment recent frames sit in a memory buffer and a low-resolution copy of the history can be read in milliseconds, so the fetching cost belongs to the implementation rather than to either policy.
Always retrieving also leaves no decision about evidence to the MLLM and costs exactly one call, which is why we adopt it.

We also tested a separate check that shows the MLLM the latest four frames and asks only whether they suffice, answered Yes or No, in the wording that separated the RTP queries best among three.
Although RTP queries ask about the current scene, the MLLM answers only 11.8\% of them directly and sends the rest to retrieval, and it answers only 1.4\% of the HR queries directly.
The check itself takes about 1.3\,s per query on both tracks, so on HR, where it changes almost no answer (18.8 against 18.8 in the rerun of \cref{tab:supp_reactive_targets}), it raises the time per query from 4.0 to 5.2\,s, and on RTP it scores 29.7 against 30.0.
On the queries it does answer directly, it is right less often than always retrieving, on 16 against 21 of 31 RTP queries and on 1 against 5 of 12 HR queries.
The MLLM therefore cannot tell reliably when the recent frames suffice, and always retrieving costs less than asking it.

\section{Responding Without the MLLM}
\label{sec:supp_verification}

\begin{table}[t]
  \caption{%
    StreamArena Pro with and without asking the MLLM at the candidates (774 queries).
    $q$+3: the query and three generated \VETs{}; 4 gen.: four generated \VETs{} without the query; $^\ast$our setting; rows without the MLLM respond at the first candidate.
    Timing, T+C: accuracy on timing alone and on both timing and content; Resp.: queries with a response; Early: queries answered before the window (\%); $M$/q: MLLM calls per query; L1--L3: timing accuracy per layer.}
  \label{tab:supp_verification}
  \centering
  \footnotesize
  \setlength{\tabcolsep}{2.4pt}
  \begin{tabular}{@{}llcccccccc@{}}
    \toprule
    Setting & MLLM & Timing & T+C & Resp. & Early & $M$/q & L1 & L2 & L3 \\
    \midrule
    $q$+3, 1\,fps$^\ast$ & \checkmark & 20.8 & 20.3 & 84.6 & 40.6 & 24.6 & 29.7 & 18.2 & 7.5 \\
     & & 7.5 & 7.4 & 99.5 & 83.5 & 0.0 & 14.3 & 4.7 & 1.1 \\
    $q$+3, 2\,fps & \checkmark & 20.8 & 20.4 & 87.0 & 46.5 & 25.3 & 31.3 & 17.8 & 5.4 \\
     & & 6.6 & 6.5 & 99.4 & 84.8 & 0.0 & 14.3 & 3.3 & 0.0 \\
    4 gen., 1\,fps & \checkmark & 19.4 & 18.9 & 82.6 & 39.5 & 26.2 & 25.5 & 17.8 & 9.7 \\
     & & 6.8 & 6.8 & 99.4 & 82.8 & 0.0 & 14.3 & 3.8 & 0.0 \\
    4 gen., 2\,fps & \checkmark & 19.8 & 19.4 & 85.7 & 44.2 & 26.9 & 29.0 & 16.1 & 10.8 \\
     & & 5.9 & 5.9 & 99.2 & 85.1 & 0.0 & 12.7 & 2.8 & 1.1 \\
    \bottomrule
  \end{tabular}
\end{table}

Selection and the MLLM's answers contribute differently depending on how long the event follows the query.
On StreamingBench PO the event comes about 8\,s after the query on average, and responding at the first candidate already reaches 43.2 against 47.6 when the MLLM answers at the candidates (45.2 against 52.8 at 2\,fps).
On StreamArena Pro the median wait is about a minute and almost half of the events come more than a minute after the query.
There, \cref{tab:supp_verification} shows that selection alone responds on nearly every query but too early on 83 to 85\% of them, because a rise in similarity also occurs for precursors and related scenes long before the event, and only the first response is scored.
Its timing accuracy falls to 5.9 to 7.5 (from 20.8 to 7.5 in our setting), close to the timing accuracy of the best fixed response delay (5.2), and drops to almost zero for events more than four minutes away.
Asking the MLLM at the candidates removes many of these early responses: their share falls to 40 to 47\%, and timing accuracy recovers to 19.4 to 20.8 at about 25 MLLM calls per query.
Candidate selection therefore decides where the MLLM looks, and the MLLM's answer decides when to respond, which matters most when the wait is long.

\section{Readiness Matching}
\label{sec:supp_readiness}

\begin{table}[t]
  \caption{%
    Readiness matching against the rise of BiSeek on StreamingBench PO, with the same embedder and MLLM.
    $t$: margin a step must exceed to be a candidate.
    Early: queries answered before the window; None: queries without a response; First: queries answered at the first step after the query (\%); Steps: steps that are candidates (\%); $M$/q: MLLM calls per query.}
  \label{tab:supp_readiness}
  \centering
  \footnotesize
  \setlength{\tabcolsep}{3pt}
  \begin{tabular}{@{}lcccccc@{}}
    \toprule
    Candidate rule & PO & Early & None & First & Steps & $M$/q \\
    \midrule
    \multicolumn{7}{@{}l}{\textit{Responding at the first candidate, without the MLLM}} \\
    Readiness, $t = 0$ & 10.0 & 90.0 & 0.0 & 98.8 & -- & -- \\
    Readiness, $t = 0.03$ & 10.0 & 89.6 & 0.4 & 98.0 & -- & -- \\
    Readiness, $t = 0.045$ & 8.0 & 74.0 & 17.2 & 79.2 & -- & -- \\
    Readiness, $t = 0.06$ & 3.6 & 42.0 & 54.4 & 44.4 & -- & -- \\
    Rise (ours) & 43.2 & 31.6 & 19.6 & 13.2 & -- & -- \\
    \multicolumn{7}{@{}l}{\textit{MLLM answering at the candidates}} \\
    Readiness, $t = 0$ & 64.4 & 18.4 & 14.4 & 10.0 & 97.4 & 8.0 \\
    Readiness, $t = 0.03$ & 46.8 & 10.4 & 36.4 & 10.0 & 48.6 & 4.7 \\
    Rise (ours) & 47.6 & 7.6 & 40.0 & 2.4 & 21.6 & 3.1 \\
    \bottomrule
  \end{tabular}
\end{table}

Readiness matching is an alternative candidate rule that asks the embedder directly whether the evidence has arrived.
At every step it embeds the frames observed so far together with the query, and compares this vector with two fixed statements that are embedded once: ``Yes. All visual evidence required to resolve the standing target has already been observed.'' and ``No. Some visual evidence required to resolve the standing target has not been observed yet.''
A step is a candidate when the cosine similarity to the first statement exceeds that to the second by more than $t$.
\Cref{tab:supp_readiness} compares this rule with the rise of BiSeek.

Without the MLLM, the first step after the query is already a candidate for 98.8\% of the queries at $t = 0$, so 90.0\% of the responses come before the window and accuracy is 10.0.
Raising $t$ does not move the candidates toward the event but removes them: at $t = 0.06$, 54.4\% of the queries receive no candidate while 44.4\% still receive one at the first step, and accuracy falls to 3.6.
The margin is thus high from the first step on and does not change when the evidence arrives, whereas the rise reaches 43.2 with the same embedder.

With the MLLM answering at the candidates, readiness matching at $t = 0$ passes 97.4\% of the steps, so the MLLM is asked at almost every step.
This reaches 64.4 at 8.0 MLLM calls per query and 12.5 per correct response, against 3.1 and 6.6 for BiSeek, and the accuracy comes from the MLLM rather than from the candidates.
At $t = 0.03$ the rule still passes 48.6\% of the steps and scores 46.8, below BiSeek at 1.5 times the calls.

\section{Embedder Replacement}
\label{sec:supp_embedder}

\begin{table}[t]
  \caption{%
    All embedders tried for candidate selection on StreamingBench PO, with the \VET{} texts of the main run.
    Joint: the decoder encodes the frames of the segment together; mean: frame embeddings averaged, the only option for two-tower encoders.
    No cand.: queries without a candidate; Prec.: candidates within 2\,s of the annotation (\%).}
  \label{tab:supp_embedder}
  \centering
  \footnotesize
  \setlength{\tabcolsep}{3.2pt}
  \begin{tabular}{@{}llcccc@{}}
    \toprule
    Embedder $E$ & Segment & $d$ & PO & No cand. & Prec. \\
    \midrule
    Qwen3-VL-Emb. (ours) & joint & 0.03 & 47.6 & 19.6 & 55.6 \\
    GME~\cite{Zhang2025gme} & joint & 0.03 & 43.6 & 20.0 & 52.7 \\
    Ops-MM~\cite{Team2025opsmmembedding} & joint & 0.03 & 41.2 & 25.2 & 52.5 \\
    VLM2Vec~\cite{Jiang2025vlm2vec} & joint & 0.03 & 21.2 & 53.6 & 51.1 \\
    VLM2Vec~\cite{Jiang2025vlm2vec} & joint & 0.015 & 40.8 & 19.6 & 48.3 \\
    \midrule
    Qwen3-VL-Emb. & mean & 0.03 & 30.8 & 43.6 & 57.1 \\
    CLIP ViT-L/14~\cite{Radford2021clip} & mean & 0.015 & 32.0 & 32.0 & 48.0 \\
    SigLIP so400m~\cite{Zhai2023siglip} & mean & 0.015 & 18.8 & 54.0 & 47.4 \\
    \bottomrule
  \end{tabular}
\end{table}

\Cref{tab:supp_embedder} extends the embedder rows of \cref{tab:abl_design}.
Among the embedders that encode the segment jointly at $d = 0.03$, ours also gives the most precise candidates and leaves the fewest queries without one.
VLM2Vec and the two-tower encoders change less over time, so at $d = 0.03$ many queries never receive a candidate, and halving $d$ restores most of the loss.
Precision stays between 47\% and 58\% in every row, so the embedders differ mainly in how many queries receive a candidate rather than in where their candidates land.
Encoding the segment jointly matters as much as the choice of model: averaging frame embeddings costs our embedder 16.8 points.

\section{Additional Qualitative Cases}
\label{sec:supp_cases}

\begin{figure*}[t]
  \centering
  \includegraphics[width=\textwidth]{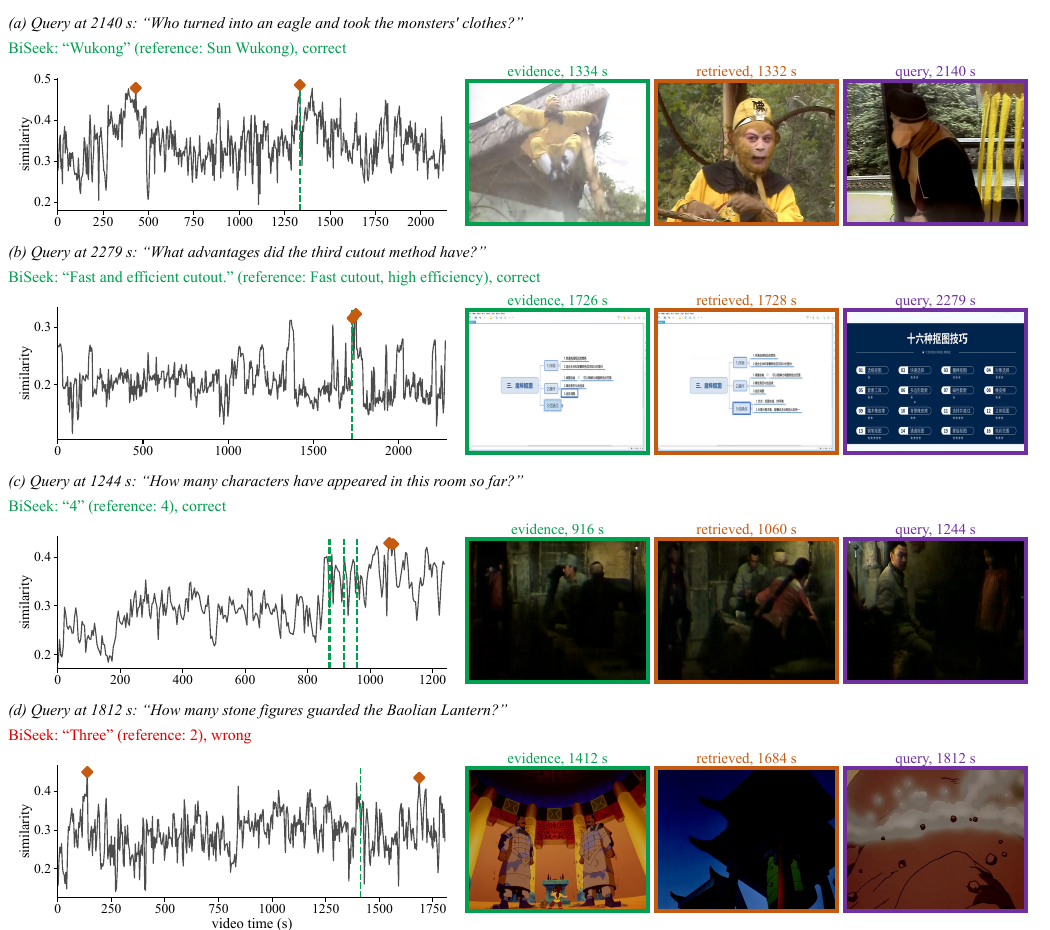}
  \caption{%
    Additional StreamArena HR queries from our runs: two answered from the retrieved evidence, one answered without it, and one failure.
    Each curve is the similarity between the query and every indexed segment when the query arrives; dashed lines mark the annotated evidence and diamonds the two segments BiSeek retrieves.
    The frames show the annotated evidence, a frame BiSeek actually retrieved and the query time.
    Queries are shortened for display.}
  \label{fig:supp_cases_reactive}
\end{figure*}

\begin{figure*}[t]
  \centering
  \includegraphics[width=\textwidth]{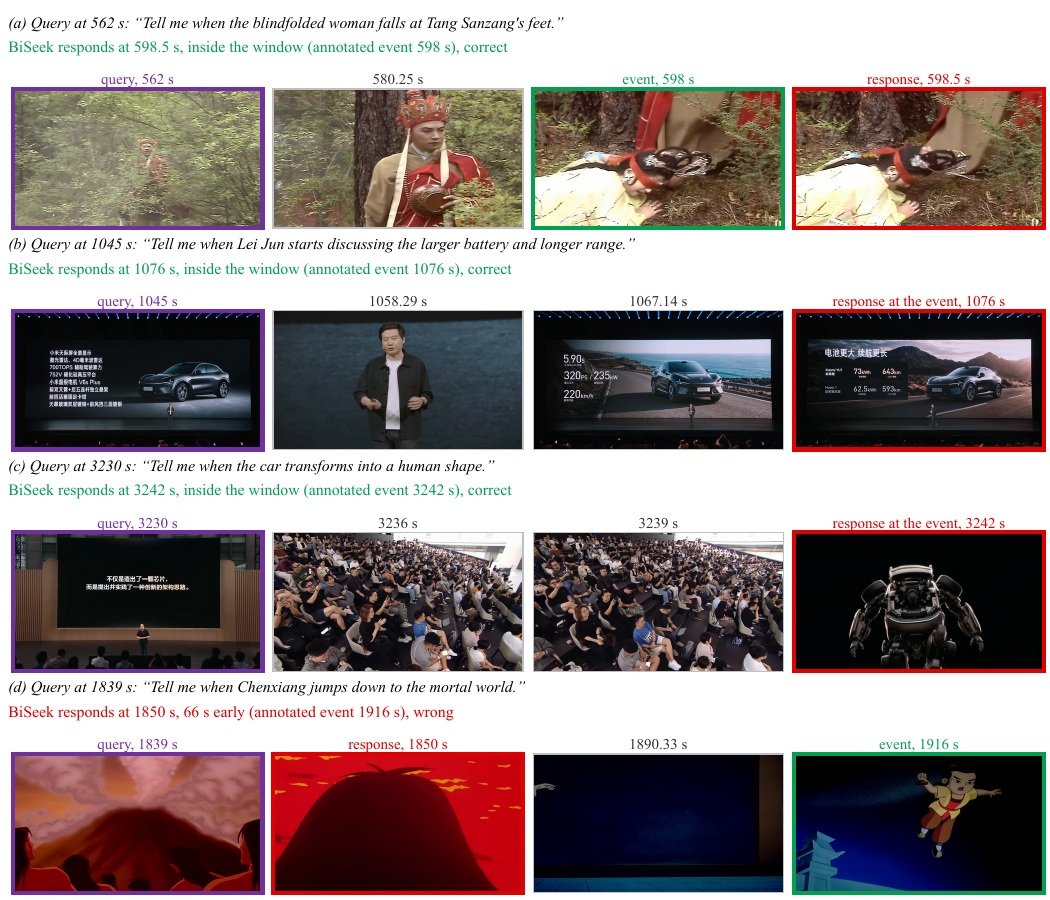}
  \caption{%
    Additional StreamArena Pro queries from our runs, three successes and one failure.
    Frames are in time order: the query (purple), the response of BiSeek (red), the annotated event (green) and one frame in between.
    Queries are shortened for display.}
  \label{fig:supp_cases_proactive}
\end{figure*}

\Cref{fig:supp_cases_reactive,fig:supp_cases_proactive} add four reactive and four proactive cases, including failures.

\paragraph{Reactive.}
In \cref{fig:supp_cases_reactive}(a) the segment holding the annotated evidence ranks first, as in \cref{fig:case_reactive}.
In (b) the evidence segment itself ranks twelfth, but the retrieved segment begins 2\,s later on the same slide, which is enough to answer.
In (c) the query asks for a count over four annotated moments, none of which is retrieved, and the answer is still correct.
In (d) the evidence segment ranks 235th, the retrieved segments show other scenes, and the MLLM answers three instead of two.

\paragraph{Proactive.}
In \cref{fig:supp_cases_proactive}(a) BiSeek responds 0.5\,s after the annotated event, and in (b) and (c) at the annotated second itself.
In (b) the response comes when the slide on battery capacity and range appears, and in (c) when the car on the screen has turned into a robot, although the audience shots in between share nothing with the query.
In (d) the response comes 66\,s early: a \VET{} describes how the jump might look, ``Chenxiang lands amidst falling rocks and red dust'', and an earlier red, dusty scene fits it, and the MLLM answers that the jump has happened.

\section{Limitations}
\label{sec:supp_limitations}

\paragraph{Reactive queries.}
Retrieval returns a fixed number of segments, so an answer spread over many moments, such as a count over a long history, is only partly covered by the retrieved evidence (\cref{fig:supp_cases_reactive}(c)).
Counting is the weakest reactive task: on StreamingBench CT BiSeek scores 42.0, against 58.0 for Response-G1, which keeps an explicit scene graph.
Segments are ranked by their similarity to the query alone, so evidence that the query does not describe visually can rank low (\cref{fig:supp_cases_reactive}(d)).
The index is unbounded and grows by one vector per segment of four frames; if memory forces a bound, evidence outside its span is lost entirely, and a 64\,s index scores 7.9 on HR, below the 10.8 of answering from eight frames sampled uniformly over the whole history.
Retrieved frames are decoded again from the stored video, so the stream itself must be retained.

\paragraph{Proactive queries.}
The \VETs{} are generated once at registration and never revised, so targets that fit an earlier scene lead to an early candidate (\cref{fig:supp_cases_proactive}(d)).
Targets that state an exact count, such as ``only five are left'', are not reliably recognised by the tested embedder.
A rise in similarity does not distinguish a precursor from the event itself; on long waits selection alone responds too early, and BiSeek relies on the MLLM's answers at the candidates, which cost about 25 MLLM calls per StreamArena Pro query (\cref{tab:supp_verification}).
Counting repeated events (OVO-Bench REC) lies outside candidate selection and is answered by the MLLM counting new occurrences in consecutive intervals.

\paragraph{Cost and scope.}
Encoding the stream with the embedder costs about as much per frame as the vision encoder of the MLLM, so BiSeek saves MLLM calls and memory rather than the encoding of each frame.
An MLLM call is not a fixed amount of work, since its cost depends on the frames and tokens it processes, so calls per correct answer are a proxy for compute.
Neither model receives audio, which is why the Omni-Source queries of StreamingBench are left out of the comparisons.

\end{document}